\documentclass[11pt]{article}

\usepackage[T1]{fontenc}
\usepackage[utf8]{inputenc}
\usepackage{times}
\usepackage{microtype}
\usepackage{graphicx}
\usepackage{booktabs}
\usepackage{tabularx}
\usepackage{amsmath,amssymb}
\usepackage[margin=1in]{geometry}
\usepackage[hidelinks]{hyperref}

\title{When the Gain Is in the Ruler\\
\large Criteria, Sampling, and Models: Quantifying Measurement Sensitivity in Post-Training and Agent Evaluation}
\author{
Jiawei Xin\\
Independent Researcher\\
ORCID: 0009-0007-9343-5642\\
\texttt{galaxyxjw@outlook.com}
\and
Minjie Chen\\
PetroChina Southwest Oil \& Gasfield Company\\
ORCID: 0000-0002-8270-5762\\
\texttt{1269736732@qq.com}
}
\date{}

\begin{document}

\maketitle

\begin{abstract}
In industrial post-training, evaluation scores directly govern operational decisions: whether to collect additional data, revise a training recipe, or deploy a checkpoint. We analyze four recurring measurement failure modes documented across a production multi-document audit agent and its post-training stack, where initial conclusions reversed once the evaluation instrument was audited. We quantify four distinct mechanisms: (1)~\textbf{scoring-criterion artifacts} (relaxing strictness from \texttt{L0} to \texttt{L3} on 213 tool-calling items increases base-model hits from 127 to 168, $+32.3\%$, compared to a 0--4 item spread across training methods, while reordering top checkpoints); (2)~\textbf{label-attribution artifacts} (reconstructing model attribution from per-call execution logs reverses which internal model ranks highest across 13 projects); (3)~\textbf{observation-window sensitivity in single-run RL attribution} (in a 340-step GRPO run, an unadjusted linear reward trend yields $t = +2.91$ over the first 200 steps but $t = +0.15$ over the full trajectory); and (4)~\textbf{reference-label and criterion instability} (revising the adjudication rubric flips $46.8\%$ of 760 paired votes---$89.6\%$ in a single direction---and reverses majority alignment on contested items from $17.6\%$ to $70.0\%$). On a matched subset of 396 items, disagreement rates follow the strict ordering \textbf{criterion ($39.4\%$) $\gg$ sampling ($13.1\%$) $>$ model family ($12.1\%$)}: swapping model families induces less disagreement than resampling the same model. We further demonstrate through controlled fine-tuning that the criterion is not only read at evaluation time but written into model weights: two LoRA adapters differing solely in the rubric version behind their supervision disagree on $74.8\%$ of held-out items, compared with $4.6\%$ for a random-seed change (exact McNemar $p = 4.0 \times 10^{-28}$, $c = 0$). Models transmit and amplify the inherited majority-class prior by $1.10\times$--$1.73\times$ relative to held-out label priors ($1.03\times$--$1.48\times$ relative to training priors), with amplification decreasing monotonically with model scale. Because production pipelines typically lack expert ground-truth sign-offs (\texttt{expert\_\allowbreak{}signatures = 0}), reported accuracies represent agreement rates with an active ruler; we propose a practical three-layer reference architecture (programmatic facts $\to$ silver standard $\to$ multi-family agreement) to make evaluation sensitivity explicit.
\end{abstract}

\section{Introduction}\label{sec:1}

In production post-training workflows, evaluation metrics function as decision variables rather than passive diagnostic reports. A change in score determines whether a team invests in data acquisition, modifies its optimization recipe, or promotes a checkpoint to deployment. Consequently, when an evaluation metric shifts, attributing that shift accurately across three competing sources---the training method, stochastic sampling, or the evaluation criterion that maps outputs to numbers---is essential.

This paper synthesizes empirical evidence from four occasions on which internal conclusions reversed within a single production system: a multi-document audit agent (a 9-stage pipeline with 8 read-only tools, four concurrent audit layers, and three-state verdicts paired with verifiable evidence chains) and its post-training stack (LoRA SFT, a defect-injection agentic data factory, chain-of-thought distillation, DPO, and GKD). Across these cases, the primary driver of the observed shift was neither the model architecture nor the optimization method, but the \emph{ruler}: the set of rules mapping model outputs to scores or labels, spanning scoring scripts, adjudication rubrics, and judge prompts.

We distinguish two related but conceptually distinct phenomena under this framework: \textbf{measurement artifacts}, in which the underlying task intent is unchanged but parser strictness, attribution bugs, or judge-family biases reorder checkpoints; and \textbf{policy or construct shifts}, in which revisions to an adjudication rubric or policy prompt redefine boundary cases and thereby invalidate comparisons across historical scores or trained checkpoints. Both phenomena enter evaluation through the ruler and produce effects that routinely exceed algorithmic gains.

Two characteristics of industrial evaluation make these effects especially consequential. First, human expert anchors are often absent at scale: in our production pipeline, expert sign-offs are zero (\texttt{expert\_\allowbreak{}signatures = 0}), and the legacy ``reference answer'' file is byte-identical to an earlier model vote log. Under this common operational condition, every reported accuracy is an agreement rate with a silver standard rather than a measure of ground-truth correctness. Second, production criteria evolve continuously: our audit rubric underwent three revisions within two weeks, and each revision altered downstream model rankings and training targets.

\paragraph{Contributions.}
\begin{enumerate}
\item \textbf{Scoring criteria dominate method differences.} On 213 tool-calling items, relaxing scoring strictness from \texttt{L0} to \texttt{L3} raises base-model hits from 127 to 168 ($+41$ hits, $+32.3\%$), whereas the spread across five training windows is only 0--4 items and checkpoint rankings reorder across rungs. We replicate this dominance on two additional settings: a 15-run document-audit ladder (median $+28.25$\,pp, maximum $+52.91$\,pp, shifting the top checkpoint from 13th to 1st place) and the four official scoring definitions of the public benchmark IFBench (criterion spread $2.7\times$ and $4.4\times$ larger than checkpoint spread in two fixed configurations).
\item \textbf{Label and policy criteria shift verdicts systematically.} Holding the judge model, evaluation items, and prompt template fixed while updating only the rubric version flips $46.8\%$ of 760 paired votes ($319/356$ in a single direction) and reverses alignment with the original labels on contested items from $17.6\%$ to $70.0\%$.
\item \textbf{Empirical ordering of disagreement sources.} On a matched set of 396 items, verdict disagreement follows \textbf{criterion ($39.4\%$) $\gg$ sampling ($13.1\%$) $>$ model family ($12.1\%$)} (exact McNemar $b = 126$, $c = 22$, $p = 6.5 \times 10^{-19}$, $3.00\times$). Model-family disagreement ($11.1\%$ across 1,963 votes) lies within the single-model resampling noise floor.
\item \textbf{Multi-family consensus measures stability rather than correctness.} On items where three distinct model families agree, agreement with the agent silver standard remains $46$--$57\%$, matching the $43$--$48\%$ band of the original labels.
\item \textbf{Criteria propagate into model weights during post-training.} In controlled SFT experiments with neutralized system prompts, two 4B LoRA adapters differing solely in the rubric version behind their supervision disagree on $74.8\%$ of held-out items, versus $4.6\%$ for a seed change (exact McNemar $p = 4.0 \times 10^{-28}$, $c = 0$). Models inherit and amplify the criterion's majority-class prior ($1.10\times$--$1.73\times$ relative to held-out label priors; $1.03\times$--$1.48\times$ relative to training priors), with amplification declining monotonically with scale. This transmission persists under verdict-only supervision, is reversible via sequential fine-tuning, and decomposes into rubric-text and policy-prompt components, with the policy prompt exerting the larger effect.
\item \textbf{An operational three-layer reference.} We outline a deployable alternative when human anchors are unavailable: combining programmatic verification (which detects that $30.5\%$ of required ``verbatim quotations'' are non-verbatim), a versioned silver standard, and multi-family agreement, reporting layer-specific agreement rates rather than unanchored accuracy claims.
\end{enumerate}

Table~\ref{tab:1} summarizes the primary effect sizes documented in this paper, grouped by the type of quantity being measured. Because absolute scores, disagreement rates, prior-amplification ratios, and attribution reversals operate on different scales, each effect size should be interpreted strictly within its measurement group.

\begin{table}[!t]
\centering
\caption{Summary of empirical effect sizes across measurement groups. Quantities are grouped by metric type and are not directly comparable across groups.}
\label{tab:1}
\footnotesize
\begin{tabularx}{\textwidth}{>{\raggedright\arraybackslash}p{2.3cm} >{\raggedright\arraybackslash}p{3.2cm} >{\raggedright\arraybackslash}p{2.9cm} X >{\raggedright\arraybackslash}p{2.3cm}}
\toprule
Group & Manipulated Factor & Measure & Effect Size & Source \\
\midrule
Absolute score & Scoring strictness (\texttt{L0} $\to$ \texttt{L3}) & Hits on 213 items & $127 \to 168$ ($+41$, $+32.3\%$); method spread 0--4 items & Sec.~\ref{sec:4.1}--\ref{sec:4.2}, Fig.~\ref{fig:2} \\
Absolute score & Strict $\to$ loose parser & Document audit (15 runs, 8,157 records) & Median $+28.25$\,pp, max $+52.91$\,pp; top model 13th $\to$ 1st & Sec.~\ref{sec:4.4}, Fig.~\ref{fig:3} \\
Absolute score & IFBench official definitions (4) & Within-model spread (6 configs) & Median $8.69$\,pp ($5.60$--$9.57$\,pp) & Sec.~\ref{sec:4.5}, Fig.~\ref{fig:4} \\
Absolute score & Judge family (4 judges) & Within-cell spread (64 cells, 1--5 scale) & Median $0.236$, max $0.398$; top cell changes in $6/8$ groups & Sec.~\ref{sec:7.7}, Fig.~\ref{fig:7} \\
Disagreement & Rubric version (\texttt{v1} $\to$ \texttt{v1.2.1}) & 760 paired votes & \textbf{46.8\%} ($319/356$ in one direction) & Sec.~\ref{sec:7.2}, Fig.~\ref{fig:6}A \\
Disagreement & Sampling ($T = 0.7$, repeated) & 190 paired votes & \textbf{14.7\%} & Sec.~\ref{sec:7.3}, Fig.~\ref{fig:6}A \\
Disagreement & Model family ($T = 0$) & 1,963 votes & \textbf{11.1\%} & Sec.~\ref{sec:7.1}, Fig.~\ref{fig:6}A \\
Disagreement & Matched comparison (396 items) & Rubric / sampling / family & $39.4\%$ / $13.1\%$ / $12.1\%$ ($b=126, c=22, p=6.5\times 10^{-19}$) & Sec.~\ref{sec:7.3}, Fig.~\ref{fig:6}B \\
Disagreement & Training criterion (4B adapters) & 131 held-out items & \textbf{74.81\%} & Sec.~\ref{sec:7.8.4}, Fig.~\ref{fig:9} \\
Disagreement & Training seed (42 vs.\ 43, 4B) & 131 held-out items & \textbf{4.58\%} ($1.33\%$ in-distribution) & Sec.~\ref{sec:7.8.4}, Fig.~\ref{fig:9} \\
Disagreement & Training policy prompt (4B) & 131 held-out items & $48.09\%$ (@\texttt{v1}) / $61.07\%$ (@\texttt{v1.2.1}) & Sec.~\ref{sec:7.8.8}, Fig.~\ref{fig:12} \\
Prior shift & Training criterion (0.8B--9B) & Output / held-out majority share & \textbf{1.10$\times$--1.73$\times$} (monotone decreasing in scale) & Sec.~\ref{sec:7.8.3}, Fig.~\ref{fig:8} \\
Prior shift & Verdict-only supervision & Output / held-out majority share & $1.04\times$--$1.87\times$ & Sec.~\ref{sec:7.8.7}, Fig.~\ref{fig:10}B \\
Prior shift & Training volume (1 $\to$ 3 epochs) & Cross-criterion gap (flipped) & $0.855 \to \mathbf{0.984}$ & Sec.~\ref{sec:7.8.5}, Fig.~\ref{fig:10}C \\
Prior shift & Sequential washout (\texttt{v1} $\to$ \texttt{v1.2.1}) & Model-to-model disagreement & $83.97\%$ vs.\ pure \texttt{v1}; $13.74\%$ vs.\ pure \texttt{v1.2.1} & Sec.~\ref{sec:7.8.6}, Fig.~\ref{fig:11} \\
Attribution & Task label vs.\ per-call \texttt{model} & 13 projects, 4 models & Ranking reverses (base best $\to$ mixed LoRA best) & Sec.~\ref{sec:5} \\
\bottomrule
\end{tabularx}
\end{table}

\paragraph{Paper Organization.} Section~\ref{sec:2} situates our findings relative to prior work on LLM-as-a-judge bias, scoring audits, contamination, RL variance, annotation reliability, and agent benchmarking. Section~\ref{sec:3} introduces the three empirical settings and terminology. Sections~\ref{sec:4}--\ref{sec:7} detail the four mechanisms, culminating in the controlled training-side experiments in Section~\ref{sec:7.8}. Section~\ref{sec:8} synthesizes the results into the ruler ladder and four propositions, Section~\ref{sec:9} presents nine operational recommendations, Section~\ref{sec:10} discusses limitations, and Section~\ref{sec:11} concludes.

\section{Related Work}\label{sec:2}

We organize related work by the layer of the evaluation stack at which measurement sensitivity arises, highlighting how our empirical findings extend each literature.

\subsection{LLM-as-a-Judge Bias and Family Differences}\label{sec:2.1}

Zheng et al.~\cite{zheng2023} demonstrated that LLM judges match human preferences roughly $80\%$ of the time while exhibiting position, verbosity, and self-enhancement biases. Panickssery et al.~\cite{panickssery2024} linked self-preference causally to self-recognition, Ye et al.~\cite[CALM]{ye2024} quantified twelve biases via controlled perturbations, and Thakur et al.~\cite{thakur2024} showed across 13 judges and 9 models that judges are systematically lenient and that high pairwise agreement can mask substantial absolute score gaps. Most closely aligned with our work, Mukherjee et al.~\cite{mukherjee2026} found that 42 LLM judges agree with one another at rates comparable to human inter-annotator agreement yet align with humans only $58$--$66\%$ of the time, indicating that judge ensembles converge toward a shared model axis rather than human judgment. Extending to post-training, Liu et al.~\cite{liu2026a} showed that non-reasoning judges induce reward hacking while gains under reasoning judges can reflect adversarial patterns transferring across evaluators. Comprehensive overviews appear in Gu et al.~\cite{gu2024}, Li et al.~\cite{li2024}, and Silva et al.~\cite{silva2026}.

\paragraph{Contribution relative to prior work.} Rather than treating bias solely as an individual judge defect to be mitigated, we quantify how much variance the choice of judge family introduces when model outputs are held fixed (4 judges $\times$ 64 cells: median spread $0.236$, maximum $0.398$ on a 1--5 scale, reversing the top configuration in $6/8$ decoding groups). We further identify a structural coupling between strictness and completeness: the strictest judge is also the only judge with missing verdicts in all $64/64$ cells. Treating extraction and parsing failures as judge-level pipeline properties aligns with the answer-extraction failure rates documented by Yan et al.~\cite{yan2025} (approximately $40\%$ for Gemma2-9B and $30\%$ for Llama3.1-8B).

\subsection{Evaluation Criteria and Scoring Scripts}\label{sec:2.2}

Fabbri et al.~\cite[SummEval]{fabbri2021} demonstrated prior to modern LLMs that metric selection alters system rankings. Pyatkin et al.~\cite[IFBench]{pyatkin2025} report strict and loose scoring side by side for verifiable instruction following, while Biderman et al.~\cite{biderman2024} documented from maintaining \texttt{lm-evaluation-harness} that benchmark scores are highly sensitive to implicit formatting and prompt conventions. Zhu et al.~\cite[ABC]{zhu2025} audited task and reward designs in agentic benchmarks, uncovering relative errors up to $100\%$, and Berriche et al.~\cite{berriche2026} showed across 8 cybersecurity benchmarks and 10 models that single pipeline choices can shift scores by over 80 percentage points and reorder leaderboards. Statistically, Miller~\cite{miller2024} formalized clustered standard errors and paired designs for LLM evaluation, whereas Delgado~\cite{delgado2026} argued from constructed canary tests that loose scoring for verifiable instruction following is unsound because it accepts both benign formatting wrappers and invalid answers.

\paragraph{Contribution relative to prior work.} We structure scoring strictness as an ordered ladder (\texttt{L0} strict $\to$ \texttt{L3} lenient) and benchmark its magnitude directly against post-training method gains on the same 213 items ($+41$ hits from strictness versus 0--4 items across training methods). We corroborate this pattern internally on a 15-run document-audit ladder and externally across IFBench's four official scoring definitions.

\subsection{Contamination and Data Leakage}\label{sec:2.3}

Black-box contamination detection methods such as min-$K\%$~\cite{shi2024} and TS-Guessing~\cite{deng2024} infer training exposure from model outputs, while Dekoninck et al.~\cite[ConStat]{dekoninck2024} quantify contamination via performance inflation against reference benchmarks. However, Duan et al.~\cite{duan2024} demonstrated that membership inference on LLMs performs near chance because i.i.d.\ assumptions fail; Ravaut et al.~\cite{ravaut2025} and Cheng et al.~\cite{cheng2025} survey this space. From a software-engineering perspective, Yang et al.~\cite{yang2022} detected widespread train/test leakage across over 100,000 notebooks via static analysis, and Singh et al.~\cite{singh2025} documented analogous distortions at the leaderboard level.

\paragraph{Contribution relative to prior work.} Consistent with Duan et al.~\cite{duan2024}, when the training corpus is directly observable in an industrial pipeline, deterministic overlap and provenance audits inside the label and split pipeline are decisive and avoid the fragility of likelihood-based black-box detection.

\subsection{RL Run-to-Run Variance and Attribution Sensitivity}\label{sec:2.4}

In deep reinforcement learning, Henderson et al.~\cite{henderson2018} showed that reported gains are tightly entangled with hyperparameter budgets, reward scaling, random seeds, and implementation details. Colas et al.~\cite{colas2018} provided statistical power analyses for seed counts, Agarwal et al.~\cite{agarwal2021} introduced stratified bootstrap intervals to expose small-sample instability, and Jordan et al.~\cite{jordan2024} argued that rigorous RL benchmarking requires roughly 100 seeds and $5$--$20\times$ typical compute budgets. In LLM post-training, Liu et al.~\cite{liu2025} found that reproducing RL-for-reasoning recipes under unified setups yields conflicting conclusions across data and configuration choices, Hochlehnert et al.~\cite{hochlehnert2025} highlighted the brittleness of reasoning benchmarks to decoding and answer matching, and Shao et al.~\cite{shao2025} showed that spurious or random rewards can still produce sizable apparent gains on MATH-500.

\paragraph{Contribution relative to prior work.} Complementing cross-run seed variance, we document a within-run attribution failure: selecting different observation windows on a single 340-step GRPO trajectory reverses the inferred trend from statistically significant improvement ($t = +2.91$ over steps 1--200) to null ($t = +0.15$ over steps 1--340) or negative slopes across 50-step windows. This aligns with observations by Kumar~\cite{kumar2026} on small tool-use agents, where seven RLVR objectives failed to exceed seed noise and $48/52$ trajectories plateaued before step 25.

\subsection{Annotation Quality: Gold, Silver, and Unanchored Regimes}\label{sec:2.5}

Plank~\cite{plank2022} argued that human label variation reflects genuine ambiguity rather than pure noise and that adopting a single ground truth is an explicit modeling decision. Ke et al.~\cite{ke2026} showed on a five-annotator benchmark that single-label datasets distort underlying annotation distributions and that LLM annotators align poorly with human label distributions. Gu et al.~\cite{gu2026} observed in expert workflows that while experts adopt AI-extracted arguments in $60\%$ of cases, LLM annotators do not substitute for independent expert judgment. On output verifiability, Worledge et al.~\cite{worledge2026} documented a sharp trade-off between abstraction and citation fidelity, with correct citation rates dropping up to $50\%$ as perceived usefulness rises up to $200\%$. Zhao et al.~\cite[HERO]{ruan2026} formalized bias-variance calibration between gold and silver labels using historical gold data.

\paragraph{Contribution relative to prior work.} Existing calibration frameworks presuppose at least partial access to human gold labels. We examine the unanchored regime (\texttt{expert\_\allowbreak{}signatures = 0}) common in internal production deployments, show that circular references and multi-family consensus cannot substitute for human anchors, and introduce programmatic verification (e.g., exact quotation checks) as a deterministic reference layer requiring neither models nor human sign-offs.

\subsection{Reliability of Agent Evaluation}\label{sec:2.6}

Yao et al.~\cite[$\tau$-bench]{yao2024} demonstrated low multi-trial consistency ($\text{pass}^8 < 25\%$) in realistic tool-agent-user environments, and Zhu et al.~\cite[ABC]{zhu2025} proposed benchmark-construction checklists. Bhat et al.~\cite{bhat2026} audited four tool-calling benchmarks, finding 92 evaluator--human disagreements ($18.5\%$) across 496 expert-reviewed tasks alongside an $18.9$\,pp range across 23 repeated runs of a single configuration. Bjarnason et al.~\cite{bjarnason2026} measured $2.2$--$6.0$\,pp single-pass $\text{pass}@1$ variation across 60,000 SWE-Bench-Verified trajectories even at temperature 0, Mustahsan et al.~\cite{mustahsan2025} applied intraclass correlation (ICC) to decompose between-item and within-item agentic variance, and Liu~\cite{liu2026b} showed that silent scorer implementation bugs reorder public agent leaderboards. Mohammadi et al.~\cite{mohammadi2025} survey agent evaluation methodologies.

\paragraph{Contribution relative to prior work.} Resampling metrics such as $\text{pass}@k$ and ICC address stochastic variance, but deterministic shifts in scoring criteria (such as $+41$ hits across \texttt{L0}--\texttt{L3}) cannot be averaged away by repeated trials. Consistent with Han and Sun~\cite{han2026}, who showed on Terminal-Bench 2.0 that harness selection rivals model selection in effect size, our results show that explicit criterion specification and versioning are prerequisites for meaningful agent comparisons.

\subsection{Scope of Reused Evaluation Logs}\label{sec:2.7}

The $2 \times 2 \times 2$ ablation scoring logs analyzed in Setting~C (Section~\ref{sec:7.7}) originate from a companion empirical study on domain-specific LLM distillation currently under submission. In this work, those logs are used solely to quantify judge-family sensitivity and completeness coupling; we do not repeat or rely upon that study's distillation conclusions.

\section{Setup: Production Settings and Terminology}\label{sec:3}

\subsection{System Context}\label{sec:3.0}

\begin{figure}[!t]
\centering
\includegraphics[width=\linewidth]{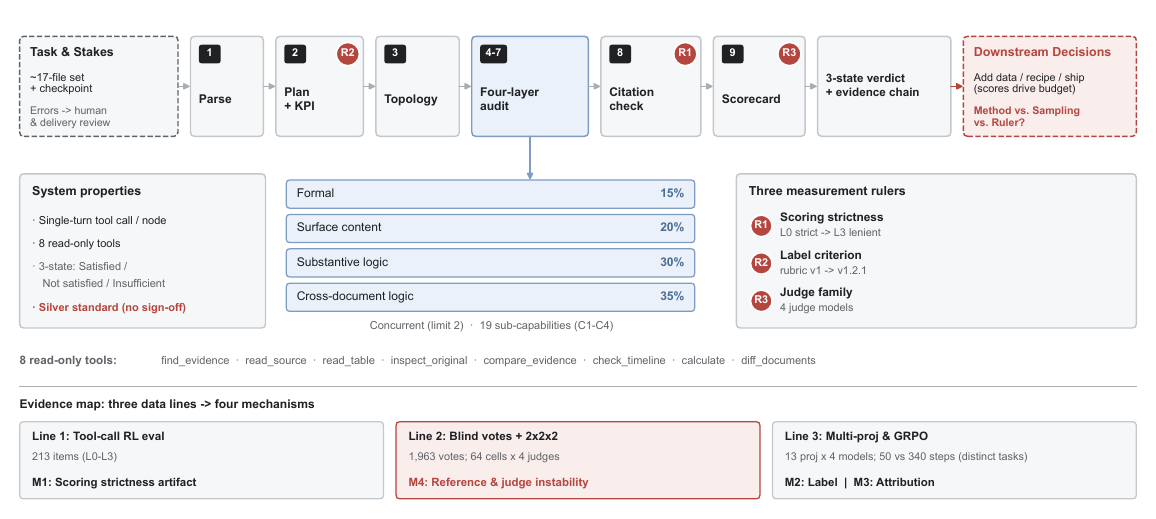}
\caption{\textbf{End-to-end multi-document audit pipeline, ruler entry points (\texttt{R1}--\texttt{R3}), and evidence map.} \textbf{Left:} A delivery package ($\approx 17$ files) and review checkpoint enter the pipeline; missed or false flags propagate directly into manual and delivery review. \textbf{Center:} The 9-stage pipeline executes single-turn tool selection per node across 8 read-only tools (\texttt{find\_\allowbreak{}evidence}, \texttt{read\_\allowbreak{}source}, \texttt{read\_\allowbreak{}table}, \texttt{inspect\_\allowbreak{}original}, \texttt{compare\_\allowbreak{}evidence}, \texttt{check\_\allowbreak{}timeline}, \texttt{calculate}, \texttt{diff\_\allowbreak{}documents}) and a concurrent 4-layer audit (Formal $15\%$, Surface content $20\%$, Substantive logic $30\%$, Cross-document logic $35\%$; concurrency limit 2; 19 sub-capabilities across C1--C4), producing a three-state verdict (\emph{Satisfied}, \emph{Not satisfied}, \emph{Insufficient evidence}) with a verifiable evidence chain. Measurement criteria enter at stages 2 (\texttt{R2}: label criterion), 8 (\texttt{R1}: scoring strictness), and 9 (\texttt{R3}: judge family). \textbf{Right:} Evaluation scores govern downstream data, recipe, and release decisions, requiring score shifts to be decomposed across method, sampling, and ruler. \textbf{Bottom:} Mapping from the three empirical data lines to the four mechanisms (M1--M4).}
\label{fig:1}
\end{figure}

All internal evidence comes from a production \textbf{multi-document audit agent} and its post-training stack. Under enterprise confidentiality agreements, we report task architecture, evaluation structure, and aggregate statistics without disclosing corpus domain details, document-type inventories, or project identifiers. Figure~\ref{fig:1} illustrates the end-to-end pipeline, the three entry points where measurement criteria operate, and the mapping from our three data lines to the four mechanisms.

Each invocation processes a delivery package of approximately 17 files against a review checkpoint and outputs a three-state verdict (\emph{Satisfied}, \emph{Not satisfied}, or \emph{Insufficient evidence}) supported by an evidence chain whose quotations are required to be verbatim-checkable. The pipeline comprises 9 stages, 8 read-only tools, and four concurrent audit layers (formal $15\%$, surface content $20\%$, substantive logic $30\%$, cross-document logic $35\%$; concurrency limit 2), spanning 19 sub-capabilities grouped into checklist parsing and instruction following (C1), long-range evidence retrieval (C2), judgment and critique (C3), and tool calling (C4, 13 sub-items). Each trajectory node performs a single-turn tool selection rather than a multi-turn ReAct loop; accordingly, our agentic findings pertain to single-turn pipeline nodes.

The post-training stack combines LoRA SFT as the primary backbone, a defect-injection agentic data factory built from 36 seed projects (difficulty ratio $6{:}3{:}1$), chain-of-thought distillation from a stronger teacher into a 27B model, DPO, and GKD. Three primary data lines supply the empirical evidence: (i) the 213-item tool-calling RL evaluation (Mechanism~1); (ii) 1,963 blind votes, rubric-version migrations, and controlled fine-tuning runs from the audit-label pipeline (Mechanism~4); and (iii) 64 cells $\times$ 4 judges from a $2 \times 2 \times 2$ ablation (judge sensitivity within Mechanism~4). Mechanism~2 derives from a 13-project four-model comparison within the same system, and Mechanism~3 compares two GRPO training runs.

\subsection{Setting A: Tool-Calling Evaluation (213 Items)}\label{sec:3.1}

Setting~A evaluates 213 internal tool-calling items across four scoring-strictness levels (\texttt{L0}--\texttt{L3}) over 14 stored result files (five evaluation windows covering base and fine-tuned checkpoints). All four strictness levels are recomputed deterministically offline from cached model outputs without re-running inference.

\subsection{Setting B: Audit Label Pipeline}\label{sec:3.2}

Setting~B comprises 1,963 blind votes generated by two model families under frozen rubric \texttt{v1} (SHA-256 prefix \texttt{8e32addb}), followed by three rubric revisions within two weeks (\texttt{v1} $\to$ \texttt{v1.1} $\to$ \texttt{v1.2} $\to$ \texttt{v1.2.1}) and downstream calibration and split runs (\texttt{cal80} on 80 items under \texttt{v1.2}, \texttt{sweep866}, and \texttt{final\_\allowbreak{}splits} under \texttt{v1.2.1}). Across all artifacts, human expert sign-offs are zero (\texttt{expert\_\allowbreak{}signatures = 0}); the sign-off column of the 322-row evaluation review table is empty.

\subsection{Setting C: Judge-Family Ablation (\texorpdfstring{$2 \times 2 \times 2$}{2x2x2})}\label{sec:3.3}

Setting~C consists of 8 decoding groups $\times$ 8 model cells $\times$ 4 judge models (256 summary rows). The four judges are \texttt{deepseek-v4.1-flash-1017}, \texttt{kimi-k3.1-pro}, \texttt{qwen3.8-max}, and \texttt{qwen4-max}, each scoring identical model outputs on a 1--5 scale.

\subsection{Terminology}\label{sec:3.4}

Throughout the paper we use three terms with fixed meanings:
\begin{itemize}
\item \textbf{Criterion (ruler):} the deterministic or prompt-specified rule set that maps model outputs to scores or labels, including scoring scripts, adjudication rubrics, and judge prompts.
\item \textbf{Reference:} the target against which a criterion compares an output, such as an original label, an agent-generated silver standard, or a programmatic fact.
\item \textbf{Anchor:} an independent human expert sign-off. In the absence of an anchor, agreement metrics quantify stability relative to a chosen reference rather than ground-truth accuracy.
\end{itemize}

\section{Mechanism 1: Scoring-Criterion Artifacts}\label{sec:4}

\subsection{The Strictness Ladder}\label{sec:4.1}

On the 213-item tool-calling set (Setting~A), we evaluate identical cached outputs under four cumulative scoring definitions, ordered from strictest (\texttt{L0}) to most lenient (\texttt{L3}), alongside the evaluator's built-in \texttt{clean\_\allowbreak{}format} field (Table~\ref{tab:2}). Notably, \texttt{clean\_\allowbreak{}format} applies \texttt{L0}-level format strictness whereas the \texttt{outcome} column applies \texttt{L3}-level task leniency, placing two columns of the same output file on opposite ends of the ladder (see Appendix~\ref{app:clean}).

\begin{table}[!t]
\centering
\caption{Scoring-strictness ladder on the 213-item tool-calling evaluation (Setting~A).}
\label{tab:2}
\small
\begin{tabularx}{\textwidth}{lXr}
\toprule
Level & Scoring Rule & Base Hits \\
\midrule
\texttt{L0} & Character-exact match; any prose prefix before the call is marked wrong; optional parameters cannot be omitted & \textbf{127 / 213} \\
\texttt{L1} & Adds tolerance for one sentence of prose before the tool call & \textbf{150} \\
\texttt{L2} & Adds string normalization (case, whitespace, state abbreviations, \texttt{,US}, numeric formats) & \textbf{167} \\
\texttt{L3} & Adds tolerance for omitting non-required schema parameters (production default) & \textbf{168} \\
\texttt{clean} & Evaluator \texttt{clean\_\allowbreak{}format} field (uses \texttt{L0} format strictness, whereas \texttt{outcome} uses \texttt{L3}; Appendix~\ref{app:clean}) & 179 \\
\bottomrule
\end{tabularx}
\end{table}

\subsection{Magnitude Comparison and Checkpoint Reordering}\label{sec:4.2}

Across all 14 evaluation runs, relaxing strictness from \texttt{L0} to \texttt{L3} flips \textbf{570 item-evaluations} from incorrect to correct and zero from correct to incorrect (verified programmatically by assertion). The transitions decompose into 321 flips from allowing a prose prefix (\texttt{L0} $\to$ \texttt{L1}), 235 from string normalization (\texttt{L1} $\to$ \texttt{L2}), and 14 from omitting optional parameters (\texttt{L2} $\to$ \texttt{L3}). For the base model, almost all of the $+41$-hit gain ($+32.3\%$, $+19.3$\,pp) occurs at \texttt{L0} $\to$ \texttt{L1} ($+23$) and \texttt{L1} $\to$ \texttt{L2} ($+17$); \texttt{L2} $\to$ \texttt{L3} adds only $+1$ hit, indicating that the production optional-parameter rule has negligible effect on this set.

By contrast, holding strictness fixed and varying the training checkpoint produces a spread of only \textbf{0--4 items} across all 14 runs: 127--131 at \texttt{L0}, 150--152 at \texttt{L1}, 167--169 at \texttt{L2}, and 168--170 at \texttt{L3}. Simultaneously, the apparent training gain over base narrows from $+5 / -1$ ($p = 0.109$) under strict scoring to $+2 / -0\text{--}1$ ($p = 0.25\text{--}0.31$) under lenient scoring. Crucially, \textbf{changing strictness reorders the top-performing checkpoints}: at \texttt{L0}, the highest-scoring runs are \texttt{window 2 / checkpoint-10} and \texttt{window 4 / checkpoint-40} (131 hits), whereas at \texttt{L3}, the highest-scoring runs are \texttt{window 1 / checkpoint-5}, \texttt{window 4 / checkpoint-40}, and \texttt{window 5 / checkpoint-50} (170 hits).

\subsection{Full Results Across Runs and Strictness Levels}\label{sec:4.3}

\begin{figure}[!t]
\centering
\includegraphics[width=\linewidth]{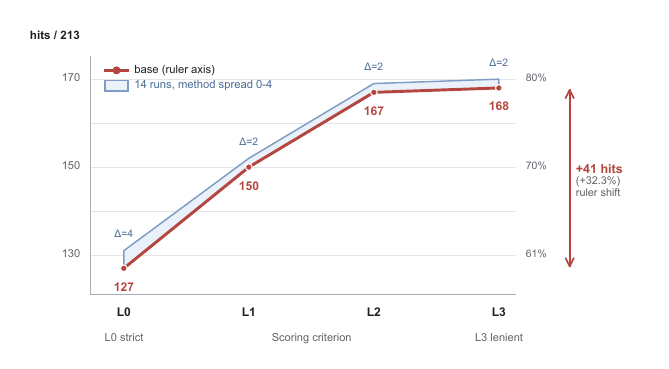}
\caption{\textbf{Scoring-strictness ladder (\texttt{L0}--\texttt{L3}) on the 213-item tool-calling evaluation.} With predictions, checkpoints, and items held fixed, relaxing strictness from \texttt{L0} to \texttt{L3} increases \texttt{base} hits from 127 to 168 ($+41$ hits, $+32.3\%$; red curve). Across all 14 window $\times$ checkpoint runs, the min--max method band (blue shaded region) spans only 0--4 items at each level ($\Delta = 4, 2, 2, 2$ at \texttt{L0}--\texttt{L3}), an order of magnitude smaller than the criterion-induced shift.}
\label{fig:2}
\end{figure}

Figure~\ref{fig:2} plots the base-model strictness trajectory against the 14-run min--max method band, and Table~\ref{tab:3} reports hit counts for all 14 result files across \texttt{L0}--\texttt{L3}.

\begin{table}[!t]
\centering
\caption{Hit counts across all 14 result files under the four strictness levels (213 items).}
\label{tab:3}
\small
\begin{tabular}{llrrrr}
\toprule
Window & Run & \texttt{L0} & \texttt{L1} & \texttt{L2} & \texttt{L3} \\
\midrule
Window 1 & base & 127 & 150 & 167 & 168 \\
Window 1 & checkpoint-10 & 128 & 151 & 167 & 168 \\
Window 1 & checkpoint-5 & 128 & 152 & 169 & \textbf{170} \\
Window 2 & base & 127 & 150 & 167 & 168 \\
Window 2 & checkpoint-10 & \textbf{131} & 151 & 168 & 169 \\
Window 2 & checkpoint-5 & 127 & 150 & 167 & 168 \\
Window 3 & base & 127 & 150 & 167 & 168 \\
Window 3 & checkpoint-10 & 128 & 151 & 168 & 169 \\
Window 3 & checkpoint-20 & 127 & 152 & 168 & 169 \\
Window 4 & base & 127 & 150 & 167 & 168 \\
Window 4 & checkpoint-30 & 130 & 152 & 168 & 169 \\
Window 4 & checkpoint-40 & \textbf{131} & 152 & 169 & \textbf{170} \\
Window 5 & base & 127 & 150 & 167 & 168 \\
Window 5 & checkpoint-50 & 127 & 152 & 169 & \textbf{170} \\
\bottomrule
\end{tabular}
\end{table}

\subsection{Internal Replication: Scoring-Criterion Ladder on Document Audit}\label{sec:4.4}

We observe an independent instance of Mechanism~1 on the document-audit task by rescoring stored outputs offline with zero additional training or inference. All 15 evaluated checkpoints are LoRA or merged weights of \texttt{Qwen3.8-27B}; this analysis represents inference-side rescoring rather than causal training-side manipulation. The two scoring modes originate directly from the production pipeline's existing rescoring script (Table~\ref{tab:4}), whose engineering documentation notes explicitly that certain checkpoints emit agentic JSON envelopes or concatenate \texttt{action=tools} and \texttt{action=final} blocks with trailing prose, causing strict \texttt{json.loads} parsing to raise \emph{Extra data} errors and record valid verdicts as missing.

\begin{table}[!t]
\centering
\caption{Strict and loose scoring definitions on the document-audit task.}
\label{tab:4}
\small
\begin{tabularx}{\textwidth}{lX}
\toprule
Criterion & Acceptance Rule \\
\midrule
\textbf{Strict} & Accepts only records whose predicted field directly contains a native three-state verdict (\texttt{native}) after strict \texttt{json.loads} parsing of the full reply \\
\textbf{Loose} & Accepts agentic envelopes, concatenated JSON objects, and trailing prose by mapping verdicts back from the findings' status field (\texttt{native + mapped}) \\
\bottomrule
\end{tabularx}
\end{table}

\begin{figure}[!t]
\centering
\includegraphics[width=\linewidth]{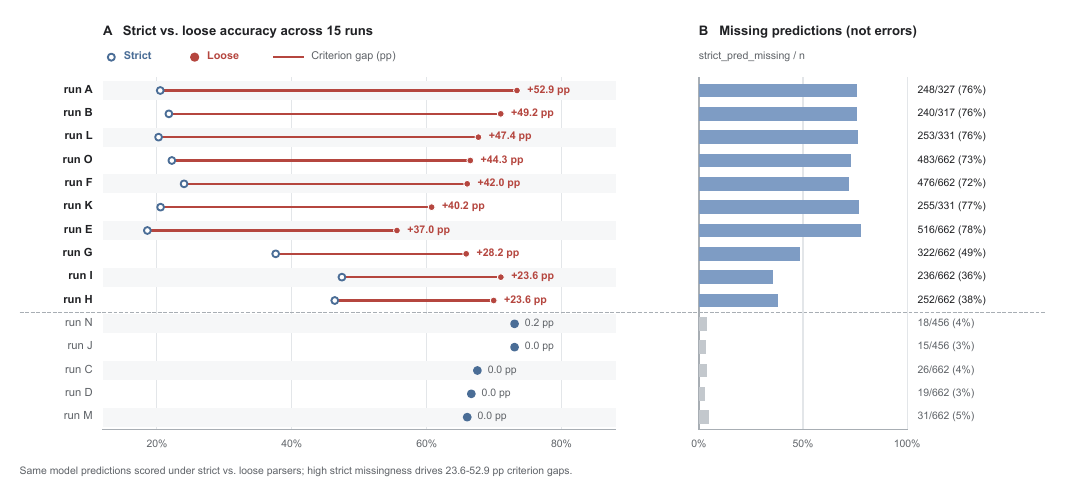}
\caption{\textbf{Strict versus loose scoring-criterion ladder on document audit across 15 runs (\texttt{run A}--\texttt{run O}).} (\textbf{A}) Rescoring identical model outputs under strict versus loose parsers yields $23.56$--$52.91$\,pp criterion gaps across 10 runs (\texttt{run A, B, E, F, G, H, I, K, L, O}) and $0.00$--$0.22$\,pp across 5 runs (\texttt{run C, D, J, M, N}). (\textbf{B}) Missing-prediction rate under strict parsing (\texttt{strict\_\allowbreak{}pred\_\allowbreak{}missing / n}): high-gap runs exhibit $35.6\%$--$77.9\%$ strict-missing predictions (236--516 items), versus $2.9\%$--$4.7\%$ (15--31 items) in low-gap runs.}
\label{fig:3}
\end{figure}

Across 15 checkpoints and 8,157 evaluation records, switching from strict to loose parsing produces a median gap of \textbf{$+28.25$\,pp} (mean $+25.91$\,pp, range $0.00$ to $+52.91$\,pp), with 10 of 15 checkpoints exhibiting gaps exceeding 10\,pp (Figure~\ref{fig:3}). The gap is governed by output formatting rather than judgment quality: checkpoints with $22$--$28\%$ native-verdict shares experience $+37$ to $+53$\,pp shifts, those at $51$--$64\%$ experience $+23$ to $+28$\,pp shifts, and those at $95$--$97\%$ experience $0.00$ to $+0.22$\,pp shifts. A checkpoint that wraps identical verdicts inside an agentic envelope drops from $73\%$ to $20\%$ under strict parsing with no change in underlying judgment quality.

This formatting sensitivity induces severe ranking reversals: one checkpoint moves from 13th place under strict scoring to 1st place under loose scoring ($+12$ ranks), while another drops from 5th to 12th ($-7$ ranks). Both criteria correspond to defensible engineering requirements---strict scoring enforces self-contained schema compliance, whereas loose scoring isolates task judgment from wrapper format. Because either choice is operationally reasonable yet reverses model selection, the scoring definition must be treated as an explicit experimental variable.

\subsection{External Validity: Official Scoring Definitions on IFBench}\label{sec:4.5}

\begin{figure}[!t]
\centering
\includegraphics[width=\linewidth]{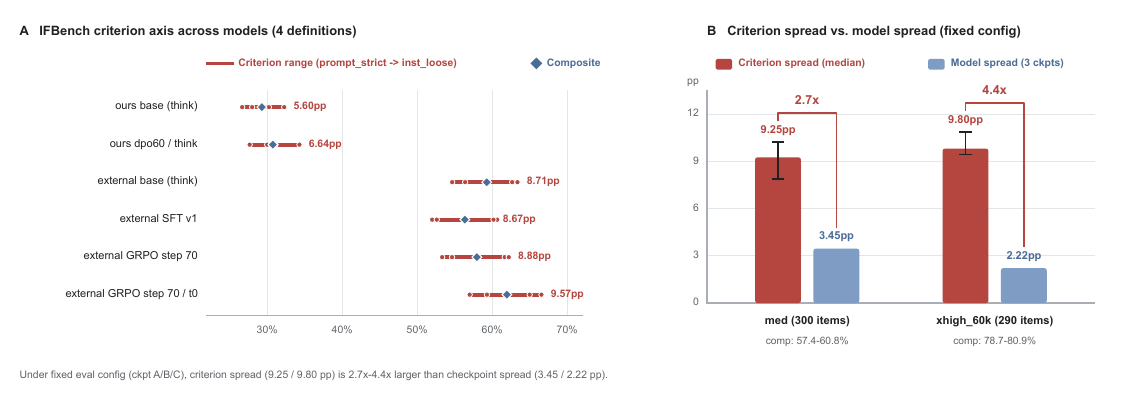}
\caption{\textbf{External validity on IFBench: criterion spread versus checkpoint spread.} (\textbf{A}) Across six model configurations, switching among IFBench's four official scoring definitions (\texttt{prompt\_\allowbreak{}strict}, \texttt{inst\_\allowbreak{}strict}, \texttt{prompt\_\allowbreak{}loose}, \texttt{inst\_\allowbreak{}loose}) yields within-model spreads of $5.60$--$9.57$\,pp around the composite mean (empty responses: 0 for internal models, 38--60 refusal blocks for external models). (\textbf{B}) Holding the evaluation configuration fixed and varying only checkpoints (A/B/C), the median criterion spread ($9.25$\,pp on \texttt{med}, 300 items; $9.80$\,pp on \texttt{xhigh\_\allowbreak{}60k}, 290 items) is $2.7\times$ and $4.4\times$ larger than the checkpoint spread ($3.45$\,pp and $2.22$\,pp).}
\label{fig:4}
\end{figure}

To test whether criterion dominance holds outside our internal tasks, we rescore stored outputs offline under the \textbf{four official scoring definitions} shipped with IFBench~\cite{pyatkin2025}: \texttt{prompt-level strict}, \texttt{instruction-level strict}, \texttt{prompt-level loose}, and \texttt{instruction-level loose}. Across six configurations (two internal, four external), the within-model spread across the four definitions has a median of \textbf{$8.69$\,pp} (range $5.60$--$9.57$\,pp), with the single strict-to-loose transition accounting for a median of $+8.00$\,pp (Figure~\ref{fig:4}A).

To compare criterion variance cleanly against model variance, we hold the evaluation configuration (prompt template, decoding settings, and serving harness) strictly fixed and vary only the training checkpoint across three checkpoints (A, B, C) in two independent evaluation configurations (Table~\ref{tab:5}, Figure~\ref{fig:4}B). In both configurations, the median criterion spread ($9.25$\,pp and $9.80$\,pp) is \textbf{$2.7\times$ and $4.4\times$ larger} than the composite checkpoint spread ($3.45$\,pp and $2.22$\,pp).

\begin{table}[!t]
\centering
\caption{IFBench external validity: within-model criterion spread versus checkpoint spread under fixed evaluation configurations.}
\label{tab:5}
\small
\begin{tabular}{llrrr}
\toprule
Configuration & Checkpoints & Criterion Spread (Median) & Checkpoint Spread (Composite) & Ratio \\
\midrule
\texttt{med} (300 items) & A / B / C & \textbf{9.25\,pp} & 3.45\,pp & \textbf{2.7$\times$} \\
\texttt{xhigh\_60k} (290 items) & A / B / C & \textbf{9.80\,pp} & 2.22\,pp & \textbf{4.4$\times$} \\
\bottomrule
\end{tabular}
\end{table}

Three audit observations from IFBench reinforce the importance of configuration hygiene. First, an initial cross-file comparison that mixed prompt templates, decoding parameters, and unparsed inference-framework error strings produced a spurious ``model spread'' of $47$--$55$\,pp, illustrating why the model axis requires a locked evaluation configuration. Second, the 38--60 empty responses observed on the external models correspond to explicit refusal objects rather than parser extraction errors. Third, four corrupted runs were detected programmatically and excluded prior to aggregation.

\section{Mechanism 2: Label- and Attribution-Artifacts}\label{sec:5}

Across 13 production audit projects, we evaluated four models (two internal checkpoints and two external models). The initial evaluation pass grouped results by the task-level \texttt{llm\_\allowbreak{}model} metadata field, which inadvertently assigned LoRA-mixed serving batches to the base model label and concluded that the base model was the strongest internal model. Rebuilding attribution directly from the per-call \texttt{model} field recorded in execution logs reversed this conclusion (Table~\ref{tab:6}): the base model achieved $142/203$ ($70.0\%$) in $81.4$\,min, whereas the mixed-LoRA checkpoint achieved $134/152$ ($88.2\%$) in $54.9$\,min, and an external flash model reached $488/499$ ($97.8\%$) in $47.4$\,min.

The remaining two external models experienced serving integration failures ($41/44$ and $39/39$ failed attempts). Separating infrastructure integration failures from task-capability scores and verifying model identity at the per-call log level rather than the batch metadata level are therefore prerequisite checks before interpreting comparative benchmarks.

\begin{table}[!t]
\centering
\caption{Model attribution reversal across 13 projects when shifting from task-level metadata to per-call execution logs.}
\label{tab:6}
\small
\begin{tabularx}{\textwidth}{lXXX}
\toprule
Pass & Attribution Rule & Inferred Internal Winner & Key Metrics \\
\midrule
v1 & Task-level \texttt{llm\_\allowbreak{}model} label (LoRA-mixed batches misattributed to base) & Base model & Base: $142/203$ ($70.0\%$), $81.4$\,min \\
v2 & Per-call \texttt{model} field in execution logs & Mixed-LoRA checkpoint & Mixed LoRA: $134/152$ ($88.2\%$), $54.9$\,min; external flash: $488/499$ ($97.8\%$), $47.4$\,min \\
\bottomrule
\end{tabularx}
\end{table}

\section{Mechanism 3: Observation-Window Sensitivity in Single-Run RL Attribution}\label{sec:6}

\subsection{Two Observational GRPO Runs}\label{sec:6.1}

We examine two GRPO training runs sharing the same \texttt{Qwen3.8-27B} base model (verified per directory on the training cluster) on two distinct tasks: tool calling (Run~A, 50 steps) and instruction following (Run~B, 340 logged steps). Table~\ref{tab:7} summarizes their logged reward and trajectory statistics.

\begin{table}[!t]
\centering
\caption{Summary of the two observational GRPO runs sharing the \texttt{Qwen3.8-27B} base model across distinct tasks.}
\label{tab:7}
\small
\begin{tabularx}{\textwidth}{lXX}
\toprule
Metric & Run A (Tool Calling) & Run B (Instruction Following) \\
\midrule
Logged steps & 50 & 340 \\
Zero-std reward fraction (mean) & $0.514$ ($0.3125$--$0.75$, $n = 50$) & $0.457$ ($0$--$0.875$, $n = 340$) \\
Reward trajectory & $0.737 \to 0.835$ (mean $0.760$, sd $\approx 0.17$) & $0.656 \to 0.663$ (mean $0.725$) \\
KL divergence & $2.1 \times 10^{-3}$ & $1.0 \times 10^{-4}$ \\
Mean completion length & 51 tokens & 2,478 tokens \\
Clipped fraction & 0 & $0.088$ \\
\bottomrule
\end{tabularx}
\end{table}

\subsection{Confounded Cross-Run Comparisons and Checkpoint Provenance}\label{sec:6.2}

Comparing Run~A and Run~B directly cannot isolate any single algorithmic factor because eight configuration dimensions changed simultaneously: \texttt{num\_\allowbreak{}generations} (4 vs.\ 8), \texttt{max\_\allowbreak{}steps} (50 vs.\ $-1$, 340 logged), \texttt{scale\_\allowbreak{}rewards} (group vs.\ none), \texttt{beta} ($0.01$ vs.\ $0.001$), \texttt{epsilon\_\allowbreak{}high} (none vs.\ $0.28$), \texttt{enable\_\allowbreak{}thinking} (false vs.\ true), LoRA rank (16 vs.\ 8), and \texttt{reward\_\allowbreak{}funcs} (shaped tool-call reward vs.\ constraint reward $1.0$ plus all-pass reward $0.0$), alongside \texttt{steps\_\allowbreak{}per\_\allowbreak{}generation} (none vs.\ 8) and \texttt{max\_\allowbreak{}completion\_\allowbreak{}length} (2,048 vs.\ 8,192).

A parallel provenance audit on downstream IFBench reporting uncovered a missing checkpoint artifact: an internally reported score of $82.27$ ($+3.8$) referenced a checkpoint path absent from the cluster, whereas the nearest traceable checkpoint scored $80.2$ ($+1.7$). Untraceable entries were excluded from analysis.

\subsection{Within-Run Observation-Window Dependence}\label{sec:6.3}

The clean evidence for Mechanism~3 lies inside Run~B alone, free of cross-run confounds. Fitting ordinary least squares (OLS) linear trends to the step-level reward trajectory across different cumulative observation windows produces contradictory conclusions (Table~\ref{tab:8}): the slope is slightly negative over the first 50 and 100 steps ($t = -0.55$ and $-0.38$), becomes strongly positive over the first 200 steps ($t = +2.91$), and returns to zero over the full 340 steps ($t = +0.15$). Across consecutive 50-step sliding windows, the slope signs alternate as $-, -, -, +, -, +$.

\begin{table}[!t]
\centering
\caption{Linear reward trends (OLS) across cumulative observation windows within the 340-step GRPO run (Run~B).}
\label{tab:8}
\small
\begin{tabular}{lrr}
\toprule
Observation Window & Slope (Reward / Step) & Naive OLS $t$ \\
\midrule
First 50 steps & $-0.00058$ & $-0.55$ \\
First 100 steps & $-0.00015$ & $-0.38$ \\
\textbf{First 200 steps} & \textbf{$+0.00035$} & \textbf{$+2.91$} \\
\textbf{Full 340 steps} & \textbf{$+0.000008$} & \textbf{$+0.15$} \\
\bottomrule
\end{tabular}
\end{table}

Two methodological points follow. First, within a single RL trajectory, the choice of stopping or reporting window determines whether the run appears to show significant gain, stagnation, or decline. Second, because sequential RL rewards exhibit temporal autocorrelation, naive OLS $t$-statistics underestimate standard errors and inflate apparent significance (such as $t = +2.91$ at step 200); evaluating RL trends therefore requires both pre-specified evaluation horizons and autocorrelation-robust inference (e.g., Newey--West standard errors or block bootstraps).

\subsection{Methodological Scope and Limitations}\label{sec:6.4}

We do not report cross-run RL variance in this section. An attempted two-seed replication (seeds 42 vs.\ 43 over 50 steps) was confounded by optimizer scheduling: because \texttt{warmup\_\allowbreak{}ratio = 0.05} scales with total training steps, the 50-step run warmed up over approximately 3 steps versus 32 steps in the 340-step run, leaving zero overlapping learning-rate steps ($0/50$). The two runs also differed in rollout-service replication (one instance vs.\ two) and omitted \texttt{vllm\_\allowbreak{}seed} from \texttt{args.json}. Accordingly, all cross-run statistics are excluded, and Mechanism~3 rests strictly on within-run window dependence. The inference-side resampling disagreement rate of Section~\ref{sec:7.3} ($14.7\%$) provides a label-level reference point rather than a training-side reward variance estimate.

\section{Mechanism 4: Reference Labels and Criterion Instability}\label{sec:7}

\subsection{Structure of the Blind Vote (1,963 Votes)}\label{sec:7.1}

Under frozen rubric \texttt{v1} (Setting~B), two independent model families evaluated 1,963 audit items blind to the original labels (Table~\ref{tab:9}). All three sources agreed on $68.6\%$ of items (1,346), while on $20.4\%$ (400 items) both models agreed with each other and overturned the original label. The remaining items split into single-model disagreement ($10.4\%$, 204 items) and three-way disagreement ($0.7\%$, 13 items), yielding an overall cross-family disagreement rate of $11.1\%$ ($217/1,963$).

\begin{table}[!t]
\centering
\caption{Agreement structure across 1,963 blind audit votes under frozen rubric \texttt{v1}.}
\label{tab:9}
\small
\begin{tabularx}{\textwidth}{Xrr}
\toprule
Agreement Category & Count & Share \\
\midrule
All three agree (original label $=$ Model~1 $=$ Model~2) & 1,346 & $68.6\%$ \\
\textbf{Both models agree with each other and overturn the original label} & \textbf{400} & \textbf{20.4\%} \\
One model retains the original label; the other changes it & 204 & $10.4\%$ \\
Both models differ from the original label and from each other & 13 & $0.7\%$ \\
\bottomrule
\end{tabularx}
\end{table}

The 400 jointly overturned items are strongly concentrated in a single target class: $346$ ($86.5\%$) shift to \emph{Insufficient evidence}, $29$ to \emph{Satisfied}, and $25$ to \emph{Not satisfied}. Specifically, the dominant transitions are \emph{Not satisfied} $\to$ \emph{Insufficient evidence} (285 items) and \emph{Satisfied} $\to$ \emph{Insufficient evidence} (61 items), with smaller flows across the remaining four off-diagonal pairs (17, 13, 12, and 12 items). Overturn rates span all four audit layers---cross-document $16.1\%$, surface $23.4\%$, substantive $23.9\%$, and formal $25.1\%$---and affect $72/322$ ($22.4\%$) of the evaluation set, confirming that instability is systemic rather than localized to one layer. Notably, items carrying an internal \textbf{conflict flag} (indicating that the item's embedded adjudication rule conflicts with the global rubric) constitute $74.8\%$ of the 400 overturned items versus $29.0\%$ of the remaining 1,563 items (relative risk $2.58\times$).

\subsection{Criterion-Version Migration}\label{sec:7.2}

We track how verdicts shift across rubric revisions using three complementary joins. Differences in sample size across analyses ($n = 767, 760, 751, 749$) reflect exact valid-record intersections across the corresponding rubric and policy runs after excluding content-moderation blocks and malformed records.

\paragraph{(a) Original labels versus final \texttt{v1.2.1} labels ($n = 1,672$ joined rows).}
Table~\ref{tab:10} cross-tabulates the original production labels against the final \texttt{v1.2.1} pipeline labels. Overall, $82.2\%$ of verdicts are retained and $17.8\%$ are rewritten. Rewriting between \emph{Not satisfied} and \emph{Insufficient evidence} is nearly symmetric ($106$ vs.\ $101$ items), indicative of boundary oscillation rather than one-directional error correction.

\begin{table}[!t]
\centering
\caption{Transition matrix between original production labels and final \texttt{v1.2.1} labels ($n = 1,672$ joined rows).}
\label{tab:10}
\small
\begin{tabular}{lrrrr}
\toprule
Original $\backslash$ \texttt{v1.2.1} & Satisfied & Not Satisfied & Insufficient & Total \\
\midrule
Satisfied & 282 & 33 & 41 & 356 \\
Not satisfied & 8 & 581 & \textbf{106} & 695 \\
Insufficient & 9 & \textbf{101} & 511 & 621 \\
\bottomrule
\end{tabular}
\end{table}

\paragraph{(b) Same model, same items, rubric version changed ($n = 760$ paired votes).}
Holding the judge model, evaluation items, and prompt template constant while migrating only the rubric version from \texttt{v1} to \texttt{v1.2.1} produces a large directional shift (Table~\ref{tab:11}): $53.2\%$ ($404/760$) of verdicts remain unchanged while \textbf{$46.8\%$ ($356/760$) flip}, with $319/356$ ($89.6\%$) moving in a single direction from \emph{Insufficient evidence} to \emph{Not satisfied}. Consequently, the marginal class distribution inverts from 501 \emph{Insufficient} / 140 \emph{Not satisfied} / 119 \emph{Satisfied} under \texttt{v1} to \textbf{478 \emph{Not satisfied}} / 174 \emph{Insufficient} / 108 \emph{Satisfied} under \texttt{v1.2.1}.

\begin{table}[!t]
\centering
\caption{Paired verdict transitions when holding the judge model, items, and prompt template fixed and updating only the rubric from \texttt{v1} to \texttt{v1.2.1} ($n = 760$ paired votes).}
\label{tab:11}
\small
\begin{tabular}{lrrrr}
\toprule
\texttt{v1} $\backslash$ \texttt{v1.2.1} & Satisfied & Not Satisfied & Insufficient & Total \\
\midrule
Satisfied & 96 & 21 & 2 & 119 \\
Not satisfied & 0 & 138 & 2 & 140 \\
Insufficient & 12 & \textbf{319} & 170 & 501 \\
\bottomrule
\end{tabular}
\end{table}

Flip rates vary systematically across audit layers (substantive $61.3\% >$ surface $55.1\% >$ cross-document $41.6\% >$ formal $25.0\%$) and are elevated on conflict-flagged items ($56.5\%$ vs.\ $37.0\%$). As a secondary effect, migrating to \texttt{v1.2.1} also improves programmatic citation fidelity, raising the verbatim-quotation hit rate from $79.7\%$ to \textbf{$90.2\%$}.

\begin{figure}[!t]
\centering
\includegraphics[width=\linewidth]{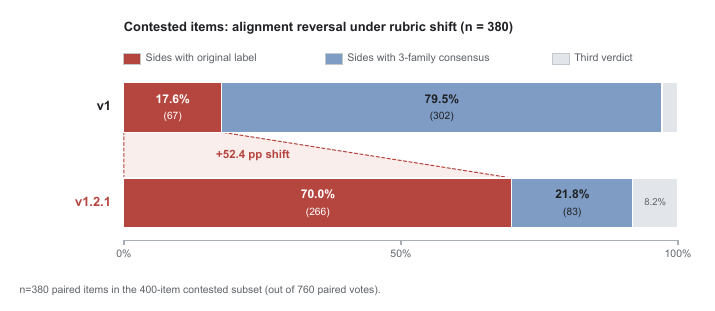}
\caption{\textbf{Alignment reversal on contested items ($n = 380$).} Among the 380 paired items falling in the 400-item contested subset, rubric \texttt{v1} aligns with the original label on $17.6\%$ ($67/380$) and with the consensus on $79.5\%$ ($302/380$; $2.9\%$ third verdict). Under \texttt{v1.2.1}, alignment reverses by $+52.4$\,pp: $70.0\%$ ($266/380$) align with the original label and $21.8\%$ ($83/380$) with the prior consensus ($8.2\%$ third verdict).}
\label{fig:5}
\end{figure}

Crucially, the rubric update reverses which reference appears to enjoy model consensus on contested items. Among the 380 paired items belonging to the 400-item contested subset (Figure~\ref{fig:5}, Table~\ref{tab:12}), \texttt{v1} aligns with the original label on only $17.6\%$ ($67/380$) and with the two-model consensus on $79.5\%$ ($302/380$). Under \texttt{v1.2.1}, alignment reverses by $+52.4$\,pp: $70.0\%$ ($266/380$) side with the original label and only $21.8\%$ ($83/380$) with the prior consensus.

\begin{table}[!t]
\centering
\caption{Alignment of the 380 paired contested items by rubric version.}
\label{tab:12}
\small
\begin{tabular}{lrr}
\toprule
Rubric Version & With Original Label & With Two-Model Consensus \\
\midrule
Rubric \texttt{v1} & 67 (\textbf{17.6\%}) & 302 (\textbf{79.5\%}) \\
Rubric \texttt{v1.2.1} & 266 (\textbf{70.0\%}) & 83 (\textbf{21.8\%}) \\
\bottomrule
\end{tabular}
\end{table}

\paragraph{(c) Final split composition.}
Among the 317 items from the 400-item contested subset entering the final \texttt{v1.2.1} splits, verdicts divide almost evenly: $163$ ($51.4\%$) align with the original label, $148$ ($46.7\%$) with the two-model consensus, and $6$ ($1.9\%$) take the third verdict.

\subsection{Ordering the Three Sources of Disagreement}\label{sec:7.3}

\begin{figure}[!t]
\centering
\includegraphics[width=\linewidth]{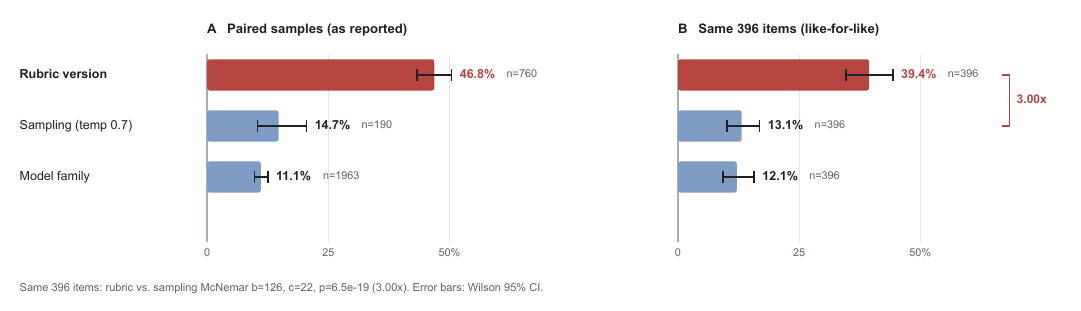}
\caption{\textbf{Verdict disagreement rates when varying one measurement source at a time.} (\textbf{A}) Paired samples as originally collected: rubric version (\texttt{v1} vs.\ \texttt{v1.2.1}, $356/760 = 46.8\%$), sampling ($T = 0.7$, $28/190 = 14.7\%$), and model family ($217/1,963 = 11.1\%$). (\textbf{B}) Matched comparison on the exact same 396 items: swapping the rubric flips $39.4\%$ ($156/396$) versus $13.1\%$ ($52/396$) for sampling and $12.1\%$ ($48/396$) for model family ($3.00\times$ sampling noise; exact McNemar $b = 126$, $c = 22$, $p = 6.5 \times 10^{-19}$). Error bars denote Wilson $95\%$ confidence intervals.}
\label{fig:6}
\end{figure}

Comparing disagreement rates across paired samples reveals a clear hierarchy (Table~\ref{tab:13}, Figure~\ref{fig:6}A): updating the rubric flips $46.8\%$ ($356/760$), resampling the same model twice at temperature $0.7$ flips $14.7\%$ ($28/190$), and switching model families at temperature $0$ flips $11.1\%$ ($217/1,963$). In an auxiliary control, agreement between temperature $0$ and temperature $0.7$ is $87.8\%$--$89.4\%$. Thus, the criterion effect is $3.2\times$ sampling noise and $4.2\times$ the cross-family difference, while model-family disagreement sits below the single-model resampling noise floor.

\begin{table}[!t]
\centering
\caption{Disagreement rates across three measurement sources on paired samples.}
\label{tab:13}
\small
\begin{tabularx}{\textwidth}{Xrr}
\toprule
Manipulated Source & Paired $n$ & Disagreement Rate \\
\midrule
Rubric version (\texttt{v1} $\to$ \texttt{v1.2.1}) & 760 & \textbf{46.8\%} \\
Sampling stochasticity (same model, $T = 0.7$, two runs) & 190 & \textbf{14.7\%} \\
Model family ($T = 0$) & 1,963 & \textbf{11.1\%} \\
\bottomrule
\end{tabularx}
\end{table}

To eliminate item-composition confounds across samples of different sizes, Figure~\ref{fig:6}B evaluates all three sources on the exact same matched subset of \textbf{$n = 396$ items}. The ordering persists: swapping the rubric flips $39.4\%$ ($156/396$) of verdicts, compared with $13.1\%$ ($52/396$) for resampling and $12.1\%$ ($48/396$) for switching model families. Rubric variation exceeds sampling noise by $3.00\times$ (exact paired McNemar $b = 126$, $c = 22$, $p = 6.5 \times 10^{-19}$). Practically, this implies that triage workflows partitioning items into green, yellow, and red confidence tiers based on cross-family disagreement ($11.1\%$) operate within the single-model sampling noise band.

\subsection{Multi-Family Agreement Does Not Establish Correctness}\label{sec:7.4}

To test whether adding a third model family resolves contested labels, we collected votes from a third distinct family on 400 items (200 contested, 200 control). On the contested subset, the third family aligned with the two-model consensus $90.0\%$ of the time and with the original label $8.5\%$ of the time; on the non-contested control subset, it agreed with the original label $89.0\%$ of the time. Its alignment with the two-model consensus was elevated on conflict-flagged items ($94.2\%$, $n = 154$, vs.\ $76.1\%$, $n = 46$) and held across all audit layers (surface $97.8\%$, formal $92.3\%$, substantive $90.6\%$, cross-document $84.2\%$), with the largest transition triple being \emph{Not satisfied} $\to$ \emph{Insufficient} $\to$ \emph{Insufficient} (139 items).

A second check evaluated the original label producer's own model family across 800 items. Under the blind rubric \texttt{v1} prompt, the producer family reproduced its own original label on only $17.7\%$ of contested items while siding with the consensus on $79.4\%$, yet reproduced $90.9\%$ of non-contested items. Contested items therefore reflect systematic prompt- and rubric-dependent boundary shifts rather than random annotation jitter.

Comparing multi-family votes against the agent-adjudicated silver standard on a small diagnostic sample ($n = 20$--$30$, enriched for contested and swing buckets; directional evidence only) reveals that three-family consensus agrees with the silver standard on only \textbf{$46$--$57\%$} of items---the same range as the original labels ($43$--$48\%$). Similarly, two additional families agree with each other on $85\%$ of items while agreeing with the silver standard on $45\%$ each; earlier two-model votes sit at $50$--$60\%$ (\texttt{v1.0}) and $63.6\%$ (\texttt{v1.1}). Cross-family consensus therefore indicates shared model interpretation of the active prompt rather than alignment with an external standard.

\subsection{Evaluation Without a Human Anchor}\label{sec:7.5}

Auditing the sign-off artifacts confirms the complete absence of human ground truth: \texttt{expert\_\allowbreak{}signatures = 0}, and the sign-off column across all 322 evaluation rows is blank. Furthermore, inspection of the 80-item calibration set shows that the file labeled ``author reading'' is byte-identical to the ``blind decisions'' file generated by an automated judge, carries \texttt{confidence: 0.94}, and explicitly cites other models' vote identifiers.

On this 80-item calibration set, agreement with the agent silver standard progresses from $56.2\%$ (original labels) to $57.4\%$ (\texttt{v1.0} two-model vote), $60.7\%$ (\texttt{v1.1} two-model vote), and $89.55\%$ (\texttt{v1.2} model votes). The final \texttt{v1.2.1} label agreement reaches $98.6\%$, which is circular because adjudication originates from the same source and is therefore excluded as a validity metric. Because production evaluation pipelines frequently operate without expert sign-offs at scale, reporting agreement explicitly by reference layer is more informative than framing silver-standard agreement as ground-truth accuracy.

\subsection{Programmatic Output Verifiability}\label{sec:7.6}

In the absence of human anchors, deterministic programmatic checks provide a model-independent reference layer. Auditing verbatim-quotation compliance against source documents across 11,508 stage-2 quotations reveals an exact-match hit rate of only \textbf{$69.5\%$}: $30.5\%$ of required ``verbatim quotations'' do not appear verbatim in the source text. Across judge configurations, exact-quote hit rates are $71.4\%$ for the third model family, $79.7\%$ for the producer family under \texttt{v1}, and \textbf{$90.2\%$} for the producer family under \texttt{v1.2.1}. Across all three evaluated models, the formal audit layer exhibits the lowest verbatim fidelity ($51.6\%$, $63.2\%$, and $68.9\%$).

Quotation quality is orthogonal to both rubric conflict and model consensus. Conflict-flagged and non-flagged items show nearly identical exact-quote rates ($69.6\%$ vs.\ $69.3\%$), and zero-hit quotation rates are indistinguishable between three-way consensus items ($6.4\%$) and contested items ($6.0\%$). Auditing internal diagnostic flags shows uneven reliability: the garbled-text flag is accurate (median unusual-character share $2.34\%$ vs.\ $0.339\%$ in controls; $20/23$ flagged cases contain Unicode \texttt{U+FFFD}), and the zero-tool-evidence flag is exact ($0/124$ contain tool-evidence strings), whereas the partial-or-zero-exact-quote flag exhibits high false-positive rates (actual zero-hit in only $3/46$ flagged cases).

\subsection{Judge-Family Sensitivity and Missingness Coupling (Setting C)}\label{sec:7.7}

\begin{figure}[!t]
\centering
\includegraphics[width=\linewidth]{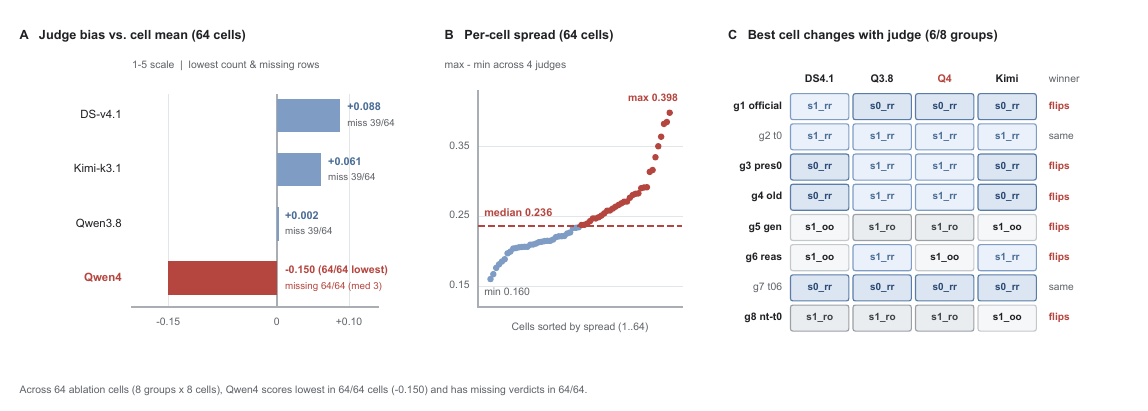}
\caption{\textbf{Judge-family systematic bias, cell-level spread, and winner instability (64 cells $\times$ 4 judges).} (\textbf{A}) Mean deviation from the 4-judge cell mean on a 1--5 scale: \texttt{qwen4-max} exhibits $-0.150$ bias, ranks lowest in $64/64$ cells, and produces missing verdicts in $64/64$ cells (median $3.0$ missing vs.\ $1.0$--$1.5$ in $39/64$ cells for the other three judges). (\textbf{B}) Sorted per-cell inter-judge spreads across all 64 cells (median $0.236$, mean $0.247$, min $0.160$, max $0.398$). (\textbf{C}) Winning cell per decoding group (8 groups $\times$ 4 judges): the highest-scoring configuration changes with judge choice in $6/8$ groups.}
\label{fig:7}
\end{figure}

Across the 64 ablation cells of Setting~C (8 decoding groups $\times$ 8 model cells, 1--5 rating scale), the four LLM judges exhibit systematic offsets relative to the four-judge cell mean (Figure~\ref{fig:7}A): \texttt{deepseek-v4.1-flash} averages $+0.088$, \texttt{kimi-k3.1-pro} $+0.061$, \texttt{qwen3.8-max} $+0.001$, and \texttt{qwen4-max} \textbf{$-0.150$}, ranking lowest in all $64/64$ cells. Per-cell inter-judge spreads have a median of \textbf{$0.236$} (mean $0.247$, range $0.160$--$0.398$; Figure~\ref{fig:7}B). While $46/64$ cells preserve the ordering ``DeepSeek highest, Qwen4 lowest,'' \textbf{the top-ranked model configuration changes with the choice of judge in $6/8$ decoding groups} (Figure~\ref{fig:7}C).

Completeness interacts directly with judge strictness. Of the 256 judge-cell rows, 181 have $n \neq 1,000$; truncation accounts for the majority of missing rows ($n \approx 1,000 - \texttt{length}$ holds in $190/256$ rows), and on the 156 truncated rows (39 cells $\times$ 4 judges), mean score shifts are nearly uniform across judges ($+0.294$ to $+0.345$), indicating a decoding-group effect rather than judge-specific bias. However, \texttt{qwen4-max} uniquely incurs missing verdicts in all $64/64$ cells (median $3.0$ missing versus $1.0$--$1.5$ in $39/64$ cells for the other judges) due to additional dimension-parsing failures. Because selective missingness can distort aggregate means depending on whether missing items are dropped or penalized, judge-level missing-verdict rates and complete-case intersection scores should be reported alongside mean ratings.

\subsection{Criterion Transmission into Model Weights: A Controlled Causal Arm}\label{sec:7.8}

Section~\ref{sec:7.2} established that changing the rubric shifts $46.8\%$ of inference-time votes. We now test whether the same criterion shift propagates into model parameters during supervised fine-tuning. Specifically, we train paired LoRA adapters on identical inputs with identical hyperparameters and random seeds, varying only which rubric version generated the supervision records.

\subsubsection{Experimental Design}\label{sec:7.8.1}

We reuse the 767 paired votes underlying Section~\ref{sec:7.2}(b) (same judge model, items, and prompt template; only the rubric differs between \texttt{v1} and \texttt{v1.2.1}). Partitioning by the payload \texttt{split} field yields 636 training items and 131 held-out items. Filtering training examples to $\texttt{input\_\allowbreak{}tokens} \leq 24,576$ leaves \textbf{389 training items} ($247/636 = 38.8\%$ dropped). The 131 held-out items are not length-filtered; all reside in the \texttt{red} (most contested) partition, and $56/131$ ($42.7\%$) exceed the training length cutoff.

Table~\ref{tab:14} specifies the single manipulated variable. A central design choice is the \textbf{neutralized system prompt}: we strip the adjudication specification and all three adjudication strategies from the original prompt, retaining only the role and output-format lines, and verify by assertion that neither the specification text nor explicit decision directives (e.g., ``must judge as not satisfied'') remain. Consequently, no model observes any criterion text during training or evaluation; any behavioral divergence between arms can enter solely through the supervision targets.

\begin{table}[!t]
\centering
\caption{Controlled design of the criterion-transmission fine-tuning experiment.}
\label{tab:14}
\small
\begin{tabularx}{\textwidth}{lXX}
\toprule
Component & Arm A (\texttt{v1}) & Arm B (\texttt{v1.2.1}) \\
\midrule
Base models & \texttt{Qwen3.5}-0.8B / 2B / 4B / 9B (same generation, four scales) & Identical \\
System prompt & Neutralized (role and output schema only) & Byte-identical \\
User inputs & 389 audit items ($\leq 24,576$ tokens) & Byte-identical \\
Training recipe & LoRA $r=16$, $\alpha=32$, dropout $0.05$, all-linear; lr $10^{-4}$ cosine, warmup $0.05$; nominal batch 16 with $\text{SP}=2$ (49 optimizer steps / epoch); bf16 + ZeRO-3; FlashAttention + padding-free; $\texttt{max\_\allowbreak{}length} = 32,768$ & Identical \\
Random seed & 42 & Identical \\
\textbf{Assistant target} & Judge's full vote record under rubric \texttt{v1} & Judge's full vote record under rubric \texttt{v1.2.1} \\
\bottomrule
\end{tabularx}
\end{table}

We note two properties of the supervision targets that define the scope of the causal interpretation. Because the target is the full structured vote record (\texttt{verdict}, \texttt{rule\_\allowbreak{}alignment}, \texttt{evidence\_\allowbreak{}sufficiency}, \texttt{overreach\_\allowbreak{}risk}, \texttt{key\_\allowbreak{}quotes}, and \texttt{rationale}), changing the rubric alters every field simultaneously. Across the 389 training items, \texttt{rationale} and \texttt{rule\_\allowbreak{}alignment} are verbatim-identical in $0/389$ pairs; median \texttt{rationale} length shifts from 165 to 219 characters, median JSON target length shifts from 807 to 866 characters, the opening phrasing register of \texttt{rule\_\allowbreak{}alignment} shifts ($50.4\%$ vs.\ $70.2\%$), and the training verdict distribution moves from 263 \emph{Insufficient evidence} / 67 \emph{Not satisfied} / 59 \emph{Satisfied} ($67.61\%$ majority) to 243 \emph{Not satisfied} / 94 \emph{Insufficient evidence} / 52 \emph{Satisfied} ($62.47\%$ majority), agreeing on verdicts in $204/389$ ($52.4\%$) items. Thus, the primary experiment captures the end-to-end pathway from criterion version through full supervision records into weights; Section~\ref{sec:7.8.7} isolates verdict-only supervision by removing all justification fields.

All models are evaluated with greedy decoding ($T = 0$, separating criterion effects from sampling variance), \texttt{enable\_\allowbreak{}thinking = false}, $\texttt{max\_\allowbreak{}tokens} = 4,096$, and the same neutralized system prompt. All 14 prediction files parse cleanly on $131/131$ held-out items. Label flip rates mirror Section~\ref{sec:7.2}(b): $185/389$ ($47.56\%$) in training and $62/131$ ($47.33\%$) held out, with 53 of the 62 held-out flips moving from \emph{Insufficient evidence} to \emph{Not satisfied} (see Appendix~\ref{app:rubric}).

\subsubsection{Main Result: Model-to-Model Disagreement}\label{sec:7.8.2}

Measuring pairwise disagreement directly between the \texttt{v1} and \texttt{v1.2.1} adapters avoids any dependence on reference labels (Table~\ref{tab:15}). Across all four model scales, two adapters trained on identical inputs and seeds diverge sharply on held-out verdicts: from \textbf{$93.89\%$} ($123/131$) at 0.8B down to \textbf{$58.78\%$} ($77/131$) at 9B, with even higher divergence on the 62 rubric-flipped items ($96.77\%$ to $74.19\%$) and consistent effects on the 75 in-distribution-length items ($92.00\%$ to $60.00\%$). Disagreement decreases monotonically with scale, indicating that larger models exhibit greater stability across criterion perturbations.

\begin{table}[!t]
\centering
\caption{Pairwise verdict disagreement between \texttt{v1}-trained and \texttt{v1.2.1}-trained adapters across model scales ($n = 131$ held-out items).}
\label{tab:15}
\small
\begin{tabular}{lrrr}
\toprule
Scale & All ($n = 131$) & Rubric-Flipped ($n = 62$) & In-Distribution Length ($n = 75$) \\
\midrule
0.8B & \textbf{93.89\%} (123) & $96.77\%$ (60) & $92.00\%$ (69) \\
2B & \textbf{89.31\%} (117) & $95.16\%$ (59) & $89.33\%$ (67) \\
4B & \textbf{74.81\%} (98) & $90.32\%$ (56) & $73.33\%$ (55) \\
9B & \textbf{58.78\%} (77) & $74.19\%$ (46) & $60.00\%$ (45) \\
\bottomrule
\end{tabular}
\end{table}

\subsubsection{Transmission Mechanism: Class-Prior Amplification Rather Than Item-Level Discrimination}\label{sec:7.8.3}

Before interpreting agreement rates, we highlight a structural property of the 62 rubric-flipped held-out items: each rubric version is nearly constant on this subset. Specifically, \texttt{label\_\allowbreak{}v1} is \emph{Insufficient evidence} on $57/62$ ($91.9\%$) items (and \emph{Satisfied} on 5), whereas \texttt{label\_\allowbreak{}v1.2.1} is \emph{Not satisfied} on $57/62$ ($91.9\%$) items (\emph{Satisfied} on 4, \emph{Insufficient evidence} on 1). Because raw agreement of $87$--$97\%$ with a model's own rubric version approximates the majority-class baseline, we evaluate transmission using \textbf{class-prior amplification} and \textbf{baseline-corrected discrimination} (Cohen's $\kappa$).

\begin{figure}[!t]
\centering
\includegraphics[width=\linewidth]{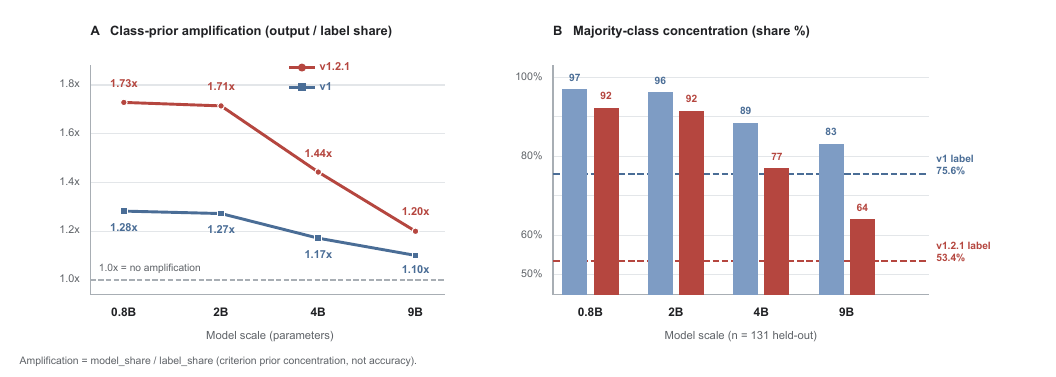}
\caption{\textbf{Class-prior amplification across model scale (0.8B--9B, $n = 131$ held-out items).} (\textbf{A}) Class-prior amplification relative to held-out rubric label priors decays monotonically with scale from $1.73\times$ (0.8B) to $1.20\times$ (9B) under \texttt{v1.2.1} and from $1.28\times$ to $1.10\times$ under \texttt{v1}. (\textbf{B}) Underlying majority-class output shares relative to held-out label baselines ($53.4\%$ \emph{Not satisfied} under \texttt{v1.2.1}; $75.6\%$ \emph{Insufficient evidence} under \texttt{v1}).}
\label{fig:8}
\end{figure}

We define class-prior amplification as the majority-class share in model outputs divided by the majority-class share in the reference labels. Table~\ref{tab:16} and Figure~\ref{fig:8} report amplification relative to the held-out label priors ($75.57\%$ \emph{Insufficient evidence} under \texttt{v1}; $53.44\%$ \emph{Not satisfied} under \texttt{v1.2.1}), alongside the corresponding ratios relative to the training-set label priors ($67.61\%$ under \texttt{v1}; $62.47\%$ under \texttt{v1.2.1}) to account for train--test distribution shift.

\begin{table}[!t]
\centering
\caption{Class-prior amplification across model scales ($n = 131$ held-out items), reported relative to both held-out label priors (Fig.~\ref{fig:8}) and training-set label priors.}
\label{tab:16}
\small
\begin{tabularx}{\textwidth}{lXX}
\toprule
Scale & \texttt{v1} Arm (Output Majority Share; vs.\ Held-Out $75.57\%$ / Train $67.61\%$) & \texttt{v1.2.1} Arm (Output Majority Share; vs.\ Held-Out $53.44\%$ / Train $62.47\%$) \\
\midrule
0.8B & $96.95\%$ (\textbf{1.28$\times$} / $1.43\times$) & $92.37\%$ (\textbf{1.73$\times$} / $1.48\times$) \\
2B & $96.18\%$ ($1.27\times$ / $1.42\times$) & $91.60\%$ ($1.71\times$ / $1.47\times$) \\
4B & $88.55\%$ ($1.17\times$ / $1.31\times$) & $77.10\%$ ($1.44\times$ / $1.23\times$) \\
9B & $83.21\%$ ($1.10\times$ / $1.23\times$) & $64.12\%$ ($1.20\times$ / $1.03\times$) \\
\bottomrule
\end{tabularx}
\end{table}

Three patterns emerge. First, changing the supervision rubric shifts each adapter's output distribution sharply toward that rubric's majority class. Second, smaller models substantially amplify the inherited class prior under both denominators: relative to held-out priors, amplification falls monotonically from $1.73\times$ to $1.20\times$ (\texttt{v1.2.1}) and $1.28\times$ to $1.10\times$ (\texttt{v1}), with the 0.8B \texttt{v1} adapter predicting \emph{Insufficient evidence} on $127/131$ items and \emph{Not satisfied} on $0/131$. Relative to training priors, amplification similarly decreases monotonically from $1.48\times$ to $1.03\times$ (\texttt{v1.2.1}) and $1.43\times$ to $1.23\times$ (\texttt{v1}), showing that at 9B under \texttt{v1.2.1} the output share ($64.12\%$) closely matches the training marginal ($62.47\%$), whereas 0.8B--4B models strongly over-concentrate on the majority class.

Baseline-corrected discrimination (Cohen's $\kappa$, Table~\ref{tab:17}) clarifies the complementary half of this mechanism. On the 62 flipped items, the \texttt{v1.2.1} adapters achieve $\kappa \approx 0$ ($-0.044$ to $0.109$), demonstrating minimal item-level boundary discrimination beyond majority-class prediction. In contrast, the \texttt{v1} adapters exhibit non-trivial discrimination that improves monotonically with scale across all 131 items ($\kappa$: $0.042 \to 0.176 \to 0.469 \to 0.585$, reaching $0.782$ on flipped items at 4B). Together, Tables~\ref{tab:16} and~\ref{tab:17} show a dual scaling behavior: as model scale decreases, item-level discrimination drops while majority-class prior amplification intensifies.

\begin{table}[!t]
\centering
\caption{Baseline-corrected item-level discrimination (Cohen's $\kappa$) across model scales.}
\label{tab:17}
\small
\begin{tabular}{lrrr}
\toprule
Scale & \texttt{v1} Arm $\kappa$ (Flipped, $n=62$) & \texttt{v1.2.1} Arm $\kappa$ (Flipped, $n=62$) & \texttt{v1} Arm $\kappa$ (All, $n=131$) \\
\midrule
0.8B & $0.251$ & \textbf{$-0.044$} & $0.042$ \\
2B & $0.315$ & \textbf{$-0.038$} & $0.176$ \\
4B & \textbf{0.782} & $0.109$ & $0.469$ \\
9B & $0.456$ & \textbf{0.031} & $0.585$ \\
\bottomrule
\end{tabular}
\end{table}

Evaluating the own-version minus cross-version agreement gap on the 62 flipped items confirms mutual exclusion across all scales: $0.903 / 0.919 / 0.952 / 0.855$ for the \texttt{v1} arm and $0.823 / 0.823 / 0.758 / 0.532$ for the \texttt{v1.2.1} arm (0.8B / 2B / 4B / 9B). All eight gaps have $95\%$ bootstrap confidence intervals (10,000 resamples) strictly above zero, and the \texttt{v1} adapters agree with \texttt{v1.2.1} labels on only $1.6\%$--$4.8\%$ of flipped items. Under \texttt{v1.2.1}, the gap declines with scale ($0.823 \to 0.532$), with the 9B interval $[0.323, 0.726]$ marginally overlapping the 0.8B interval $[0.694, 0.936]$; across the four \texttt{v1}-arm scales, confidence intervals overlap, indicating no statistically distinguishable scale trend on that metric. Consistent with Section~\ref{sec:7.1}, conflict-flagged items are enriched among the 62 flipped items ($61.3\%$ vs.\ $37.7\%$; two-sided Fisher exact $p = 0.0087$, relative risk $1.63\times$), whereas the 9B \texttt{v1.2.1} adapter's $19.4\%$ \emph{Insufficient evidence} predictions on flipped items show no significant association with the conflict flag ($p = 0.37\text{--}0.51$).

\subsubsection{Seed-Noise Control}\label{sec:7.8.4}

\begin{figure}[!t]
\centering
\includegraphics[width=\linewidth]{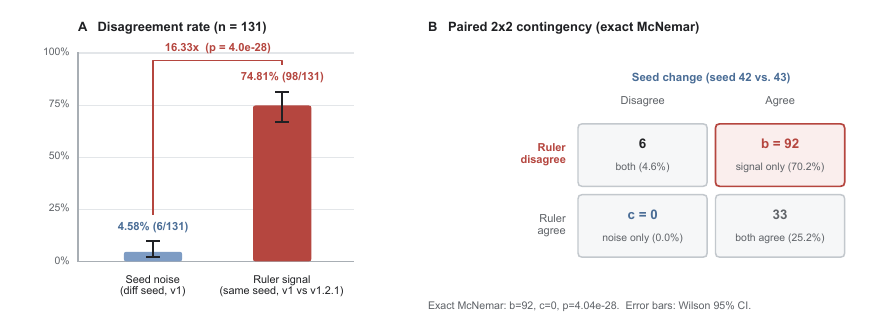}
\caption{\textbf{Seed-noise control versus criterion signal at 4B ($n = 131$ held-out items).} (\textbf{A}) Changing the random training seed (42 vs.\ 43) under fixed rubric \texttt{v1} alters $4.58\%$ ($6/131$) of held-out verdicts, whereas switching the training rubric (\texttt{v1} vs.\ \texttt{v1.2.1}) under fixed seed 42 alters $74.81\%$ ($98/131$)---a $16.33\times$ signal-to-noise ratio (Wilson $95\%$ CIs). (\textbf{B}) Exact paired $2 \times 2$ McNemar contingency table showing $b = 92$ criterion-only disagreements and $c = 0$ seed-only disagreements ($p = 4.0 \times 10^{-28}$).}
\label{fig:9}
\end{figure}

To benchmark the $74.81\%$ criterion-induced disagreement at 4B against training stochasticity, we compare three 4B adapters: (A) \texttt{v1} labels, seed 42; (B) \texttt{v1} labels, seed 43; and (C) \texttt{v1.2.1} labels, seed 42 (Figure~\ref{fig:9}, Table~\ref{tab:18}). Inspection of \texttt{args.json} confirms that runs A and B differ across 343 fields in only five entries: four output paths and the integer \texttt{seed} (all optimization, schedule, LoRA, data, and sequence-parallelism settings are identical).

\begin{table}[!t]
\centering
\caption{Seed-noise control versus criterion signal at 4B, with exact paired McNemar tests.}
\label{tab:18}
\footnotesize
\begin{tabular}{lrrrrr}
\toprule
Subset & $n$ & Seed Noise (A vs.\ B) & Criterion Signal (A vs.\ C) & Ratio & McNemar ($b / c / p$) \\
\midrule
All held-out & 131 & \textbf{4.58\%} (6) & \textbf{74.81\%} (98) & \textbf{16.3$\times$} & $92$ / \textbf{0} / $4.0 \times 10^{-28}$ \\
In-distribution length & 75 & $1.33\%$ (1) & $73.33\%$ (55) & $55.1\times$ & $54$ / \textbf{0} / $1.1 \times 10^{-16}$ \\
Rubric-flipped & 62 & $3.23\%$ (2) & $90.32\%$ (56) & $28.0\times$ & $54$ / \textbf{0} / $1.1 \times 10^{-16}$ \\
\bottomrule
\end{tabular}
\end{table}

Across all three subsets, $c = 0$: every item sensitive to the random seed is a strict subset of items shifted by the criterion. Moreover, the 6 seed disagreements are directionally isotropic ($2 / 2 / 2$ across three transition directions) and leave overall agreement with \texttt{label\_\allowbreak{}v1} virtually unchanged ($0.832$ vs.\ $0.824$), whereas $90/98$ criterion disagreements move directionally from \emph{Insufficient evidence} to \emph{Not satisfied}. Because this control spans two seeds over one epoch (49 steps), we report $4.58\%$ specifically as a two-seed disagreement baseline.

\subsubsection{Training-Volume and Epoch Dose-Response}\label{sec:7.8.5}

\begin{figure}[!t]
\centering
\includegraphics[width=\linewidth]{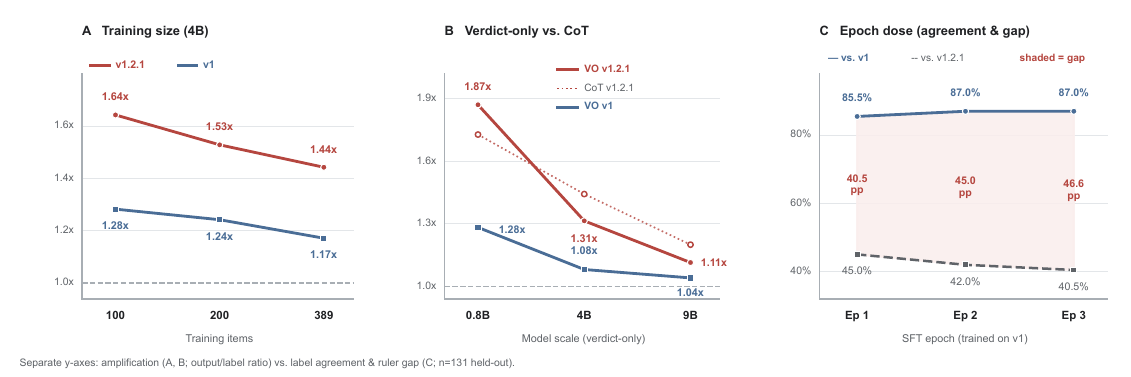}
\caption{\textbf{Training dose-response curves on held-out items ($n = 131$).} (\textbf{A}) Training set size (4B): class-prior amplification decreases as training items increase from 100 to 389 ($1.64\times \to 1.53\times \to 1.44\times$ for \texttt{v1.2.1}; $1.28\times \to 1.24\times \to 1.17\times$ for \texttt{v1}). (\textbf{B}) Verdict-only versus full-record (CoT) supervision (dashed reference from Fig.~\ref{fig:8}): verdict-only training increases prior amplification at 0.8B ($1.87\times$ vs.\ $1.73\times$) and reduces it at 4B ($1.31\times$ vs.\ $1.44\times$) and 9B ($1.11\times$ vs.\ $1.20\times$). (\textbf{C}) Epoch dose (4B trained on \texttt{v1}): agreement with \texttt{v1} remains $85.5\%$--$87.0\%$ while agreement with \texttt{v1.2.1} falls from $45.0\%$ to $40.5\%$, widening the overall cross-criterion gap from $40.5$\,pp to $46.6$\,pp.}
\label{fig:10}
\end{figure}

We evaluate how training volume shapes criterion transmission along two axes: dataset size ($100 \to 200 \to 389$ items at 4B; Figure~\ref{fig:10}A) and training epochs (a single 3-epoch 4B run on \texttt{v1} labels checkpointed after each epoch; Table~\ref{tab:19}, Figure~\ref{fig:10}C). Increasing training set size from 100 to 389 items reduces class-prior amplification monotonically ($1.64\times \to 1.53\times \to 1.44\times$ under \texttt{v1.2.1}; $1.28\times \to 1.24\times \to 1.17\times$ under \texttt{v1}), indicating that additional unique items mitigate prior collapse. Conversely, repeating the same 389 items across 1 to 3 epochs widens cross-criterion separation: while epoch-1 and epoch-3 verdicts differ on only $6.87\%$ of all items ($5.33\%$ in-distribution, $8.06\%$ flipped), flipped-item alignment with \texttt{v1} rises from $90.3\%$ to \textbf{$98.4\%$}, pushing the flipped-item cross-criterion gap from $0.855$ to \textbf{$0.984$} with zero flipped items remaining on the \texttt{v1.2.1} side by epoch 3. Because the 3-epoch run uses a longer cosine learning-rate schedule than the 1-epoch main adapter, its epoch-1 agreement ($0.855$ vs.\ $0.832$) is not directly comparable as a seed control.

\begin{table}[!t]
\centering
\caption{Epoch dose-response for a 3-epoch 4B run trained on \texttt{v1} labels ($n = 131$ held-out items).}
\label{tab:19}
\small
\begin{tabular}{lrrrrr}
\toprule
Checkpoint & vs.\ \texttt{label\_v1} & vs.\ \texttt{label\_v1.2.1} & Gap (All) & Gap (Flipped) & Flipped on \texttt{v1} \\
\midrule
Epoch 1 & $0.855$ & $0.450$ & $0.405$ & $0.855$ & $90.3\%$ \\
Epoch 2 & $0.870$ & $0.420$ & $0.450$ & $0.952$ & $96.8\%$ \\
Epoch 3 & $0.870$ & $0.405$ & $0.466$ & \textbf{0.984} & \textbf{98.4\%} \\
\bottomrule
\end{tabular}
\end{table}

\subsubsection{Sequential Washout and Reversibility}\label{sec:7.8.6}

\begin{figure}[!t]
\centering
\includegraphics[width=\linewidth]{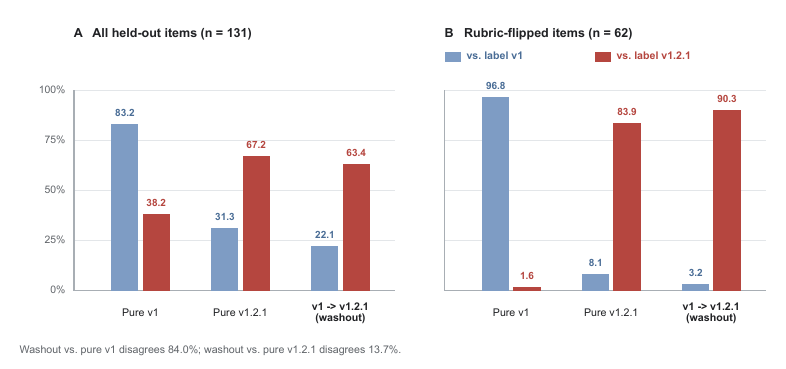}
\caption{\textbf{Sequential training washout (\texttt{v1} $\to$ \texttt{v1.2.1}) at 4B ($n = 131$ held-out; $n = 62$ rubric-flipped).} Sequential fine-tuning largely overwrites the stage-1 criterion prior: agreement with \texttt{v1.2.1} labels reaches $63.4\%$ overall ($90.3\%$ on flipped items), while \texttt{v1} agreement drops to $22.1\%$ ($3.2\%$ on flipped items). Pairwise output disagreement of the washout model is $84.0\%$ against \texttt{pure\_v1} versus $13.7\%$ against \texttt{pure\_v1.2.1}.}
\label{fig:11}
\end{figure}

To test whether criterion writing is reversible, we fine-tune the 4B adapter sequentially for one epoch on \texttt{v1} labels followed by one epoch on \texttt{v1.2.1} labels (Table~\ref{tab:20}, Figure~\ref{fig:11}). Directly comparing model outputs without reference labels, the washout adapter disagrees with the pure \texttt{v1} adapter on \textbf{$83.97\%$} of held-out items and with the pure \texttt{v1.2.1} adapter on only \textbf{$13.74\%$}. Moreover, its \emph{Not satisfied} output share ($111/131 = 84.7\%$) is even more concentrated than the pure \texttt{v1.2.1} adapter ($101/131 = 77.1\%$). Criterion writing into weights is therefore reversible and dominated by the most recent supervision criterion: updating a rubric alters not only evaluation comparability but also the resulting trained model.

\begin{table}[!t]
\centering
\caption{Sequential washout at 4B: one epoch on \texttt{v1} followed by one epoch on \texttt{v1.2.1} ($n = 131$ held-out items).}
\label{tab:20}
\small
\begin{tabularx}{\textwidth}{Xrrr}
\toprule
Adapter & vs.\ \texttt{label\_v1} & vs.\ \texttt{label\_v1.2.1} & Verdicts (Not Sat.\ / Insuff.\ / Sat.) \\
\midrule
Pure \texttt{v1} (1 epoch) & $0.832$ & $0.382$ & $5$ / $116$ / $10$ \\
Pure \texttt{v1.2.1} (1 epoch) & $0.313$ & $0.672$ & $101$ / $24$ / $6$ \\
\textbf{Washout (\texttt{v1} $\to$ \texttt{v1.2.1})} & \textbf{0.221} & \textbf{0.634} & \textbf{111} / $10$ / $10$ \\
\bottomrule
\end{tabularx}
\end{table}

\subsubsection{Verdict-Only Supervision Control}\label{sec:7.8.7}

To separate verdict-boundary transmission from stylistic register shifts in the auxiliary fields (\texttt{rationale}, \texttt{rule\_\allowbreak{}alignment}, \texttt{evidence\_\allowbreak{}sufficiency}, \texttt{overreach\_\allowbreak{}risk}, and \texttt{key\_\allowbreak{}quotes}), we strip all non-verdict fields from the assistant targets and repeat training across 0.8B, 4B, and 9B (the 2B arm was omitted; Table~\ref{tab:21}, Figure~\ref{fig:10}B).

\begin{table}[!t]
\centering
\caption{Verdict-only supervision control across 0.8B, 4B, and 9B ($n = 131$ held-out items).}
\label{tab:21}
\small
\begin{tabular}{lrrr}
\toprule
Scale & Amplification (\texttt{v1}) & Amplification (\texttt{v1.2.1}) & Model-to-Model Disagreement \\
\midrule
0.8B & $1.2828\times$ & \textbf{1.8714$\times$} ($131/131$ \emph{Not satisfied}) & \textbf{100.00\%} (131) \\
4B & $1.0808\times$ & $1.3143\times$ & $67.94\%$ (89) \\
9B & $1.0404\times$ & $1.1143\times$ & $51.91\%$ (68) \\
\bottomrule
\end{tabular}
\end{table}

Removing all justification text preserves both criterion transmission and monotone scale decay ($1.04\times$--$1.87\times$ relative to held-out label priors; pairwise disagreement $100.0\% \to 67.9\% \to 51.9\%$). At 0.8B, verdict-only supervision intensifies prior collapse ($1.87\times$ vs.\ $1.73\times$ under full-record supervision, predicting \emph{Not satisfied} on all $131/131$ items), confirming that class-prior amplification does not depend on stylistic cues in rationale text.

\subsubsection{Factorial \texorpdfstring{$2 \times 2$}{2x2} Decomposition: Rubric Text Versus Policy Prompt}\label{sec:7.8.8}

\begin{figure}[!t]
\centering
\includegraphics[width=\linewidth]{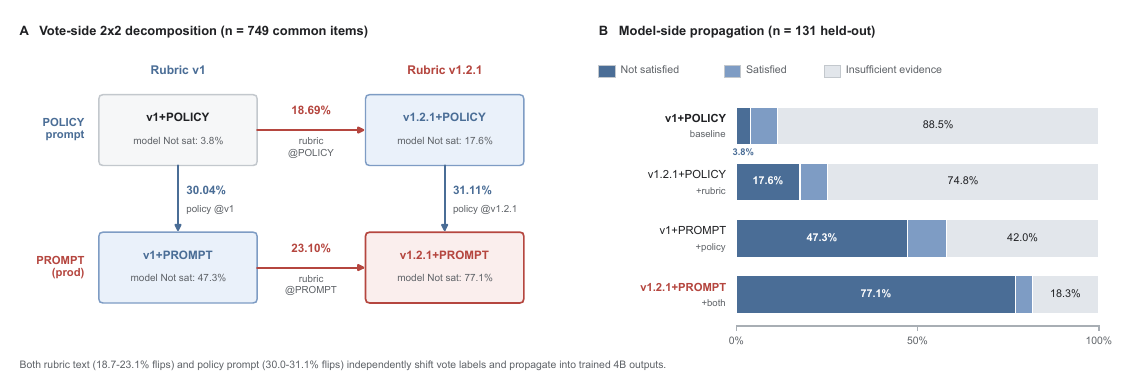}
\caption{\textbf{Factorial $2 \times 2$ decomposition of the measurement criterion (\texttt{rubric $\times$ policy}).} (\textbf{A}) Vote-side flip rates across $n = 749$ common items: changing rubric text (\texttt{v1} $\to$ \texttt{v1.2.1}) flips $18.69\%$ ($140/749$ at original policy) and $23.10\%$ ($173/749$ at revised policy), whereas changing the policy prompt flips $30.04\%$ ($225/749$ at \texttt{v1}) and $31.11\%$ ($233/749$ at \texttt{v1.2.1}). (\textbf{B}) Model-side propagation at 4B ($n = 131$ held-out items): the \emph{Not satisfied} prediction share rises monotonically from $3.8\%$ (\texttt{v1+POLICY}) to $17.6\%$ (+rubric), $47.3\%$ (+policy), and $77.1\%$ (+both).}
\label{fig:12}
\end{figure}

An operational adjudication criterion comprises at least two separable levers: the \textbf{rubric text} (domain rules) and the \textbf{policy prompt} (adjudication instructions governing borderline cases). We cross $\{\texttt{v1}, \texttt{v1.2.1}\}$ rubric text $\times$ $\{\text{original policy}, \text{revised policy}\}$ to generate four supervision sets on $n = 749$ common items and train one 4B adapter per cell (Figure~\ref{fig:12}, Tables~\ref{tab:22} and~\ref{tab:23}).

\begin{table}[!t]
\centering
\caption{Vote-side $2 \times 2$ factorial decomposition ($n = 749$ common items).}
\label{tab:22}
\small
\begin{tabularx}{\textwidth}{Xrr}
\toprule
Contrast & Flips & Rate \\
\midrule
Rubric text effect @ original policy & 140 & \textbf{18.69\%} \\
Rubric text effect @ revised policy & 173 & \textbf{23.10\%} \\
Policy prompt effect @ \texttt{v1} & 225 & \textbf{30.04\%} \\
Policy prompt effect @ \texttt{v1.2.1} & 233 & \textbf{31.11\%} \\
\bottomrule
\end{tabularx}
\end{table}

\begin{table}[!t]
\centering
\caption{Model-side $2 \times 2$ factorial decomposition at 4B ($n = 131$ held-out items).}
\label{tab:23}
\small
\begin{tabularx}{\textwidth}{Xrr}
\toprule
Contrast & Disagreements & Rate \\
\midrule
Rubric text effect @ original policy & 22 & \textbf{16.79\%} \\
Rubric text effect @ revised policy & 40 & \textbf{30.53\%} \\
Policy prompt effect @ \texttt{v1} & 63 & \textbf{48.09\%} \\
Policy prompt effect @ \texttt{v1.2.1} & 80 & \textbf{61.07\%} \\
\bottomrule
\end{tabularx}
\end{table}

Both components independently shift votes and trained-model predictions, and the policy-prompt effect dominates and amplifies further through fine-tuning: a $30.0\%$--$31.1\%$ vote-level flip rate expands to $48.1\%$--$61.1\%$ disagreement between trained 4B adapters, compared with $16.8\%$--$30.5\%$ for rubric text. Across the four cells, the held-out \emph{Not satisfied} prediction share rises monotonically: $3.82\%$ (\texttt{v1}+original) $\to$ $17.56\%$ (+rubric) $\to$ $47.33\%$ (+policy) $\to$ $77.10\%$ (+both).

\begin{figure}[!t]
\centering
\includegraphics[width=\linewidth]{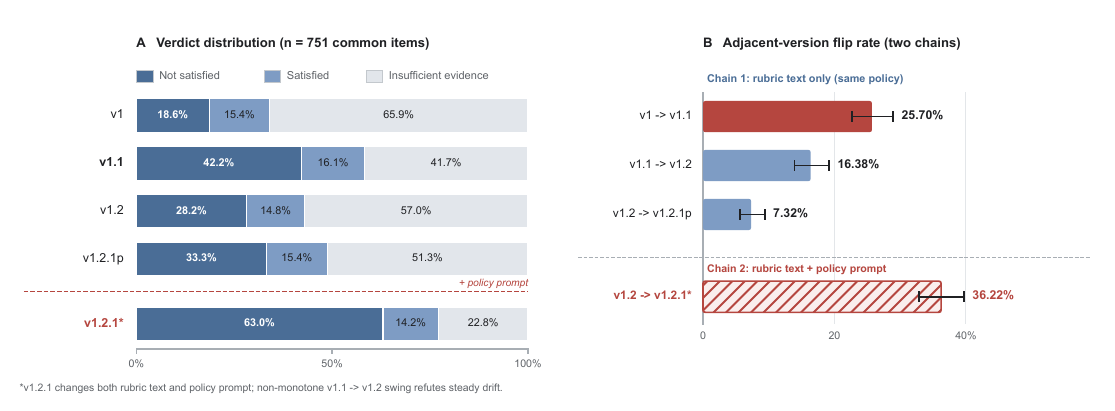}
\caption{\textbf{Rubric-version verdict distributions and adjacent-version flip rates ($n = 751$ common items).} (\textbf{A}) Three-state verdict distributions across five rubric versions. Under the text-only sequence (\texttt{v1} $\to$ \texttt{v1.1} $\to$ \texttt{v1.2} $\to$ \texttt{v1.2.1p}), verdict shifts are non-monotonic (\texttt{v1.1} reaches $42.2\%$ \emph{Not satisfied} before \texttt{v1.2} returns to $28.2\%$), whereas \texttt{v1.2.1*} (adding the revised policy prompt) pushes \emph{Not satisfied} to $63.0\%$. (\textbf{B}) Adjacent flip rates separate text-only updates (decaying $25.70\% \to 16.38\% \to 7.32\%$) from the combined rubric-plus-policy transition (\texttt{v1.2} $\to$ \texttt{v1.2.1*}, $36.22\%$). Error bars show Wilson $95\%$ CIs.}
\label{fig:13}
\end{figure}

Training 4B adapters sequentially on each historical rubric version under the original policy reproduces the non-monotonic vote-side trajectory observed across $n = 751$ common items (Figure~\ref{fig:13}): held-out \emph{Not satisfied} rates move from $3.82\%$ (\texttt{v1}) to $19.08\%$ (\texttt{v1.1}), pull back to $6.87\%$ (\texttt{v1.2}), and rise again to $17.56\%$ (\texttt{v1.2.1} with original policy), mirroring the vote-side swing from $18.6\%$ to $42.2\%$ (\texttt{v1.1}) and back to $28.2\%$ (\texttt{v1.2}). Adjacent text-only flips decay monotonically ($25.70\% \to 16.38\% \to 7.32\%$), whereas introducing the revised policy prompt at \texttt{v1.2.1*} causes adjacent flips to jump to $36.22\%$. Each iteration of the criterion's revision history is thus faithfully reflected in the fine-tuned weights.

\subsubsection{Optimization Diagnostics}\label{sec:7.8.9}

To verify that behavioral divergence between arms does not stem from optimization failure, Table~\ref{tab:24} compares terminal training loss, token accuracy, and gradient norms across scales and seeds. First, changing the seed at 4B alters terminal loss by only $0.0029$ ($0.3445$ vs.\ $0.3416$) and token accuracy by $0.0005$ ($0.8953$ vs.\ $0.8958$), corroborating the low seed sensitivity in Section~\ref{sec:7.8.4}. Second, the \texttt{v1.2.1} arm exhibits systematically higher terminal loss by $0.13$--$0.16$ across all three scales, attributable to longer target strings (median \texttt{rationale} 219 vs.\ 165 characters; full JSON 866 vs.\ 807) and a different target class entropy. Third, this moderate loss offset cannot explain the $0.85$--$0.95$ flipped-item behavioral gap: under-optimization would revert outputs toward a generic base distribution rather than concentrating directionally onto \texttt{v1.2.1}-specific verdicts ($72.6\%$--$87.1\%$ agreement with \texttt{label\_\allowbreak{}v1.2.1} vs.\ $4.8\%$--$19.4\%$ with \texttt{label\_\allowbreak{}v1}).

\begin{table}[!t]
\centering
\caption{Optimization diagnostics (mean over final 10 steps) across scales, rubric arms, and seeds.}
\label{tab:24}
\small
\begin{tabular}{lrrr}
\toprule
Run & Terminal Loss & Token Accuracy & Mean Grad Norm \\
\midrule
4B \texttt{v1} (seed 42) & \textbf{0.3445} & $0.8953$ & $0.8861$ \\
4B \texttt{v1} (seed 43) & \textbf{0.3416} & $0.8958$ & $0.8829$ \\
4B \texttt{v1.2.1} (seed 42) & $0.4706$ & $0.8681$ & $0.9069$ \\
0.8B \texttt{v1} / \texttt{v1.2.1} & $0.5358$ / $0.6944$ & $0.8585$ / $0.8308$ & $1.2129$ / $1.2451$ \\
9B \texttt{v1} / \texttt{v1.2.1} & $0.3189$ / $0.4392$ & $0.9015$ / $0.8731$ & $0.6758$ / $0.7060$ \\
\bottomrule
\end{tabular}
\end{table}

\subsubsection{Scope and Constraints of the Causal Arm}\label{sec:7.8.10}

Ten boundary conditions govern the interpretation of Section~\ref{sec:7.8}:
\begin{enumerate}
\item \textbf{Scale and generation mismatch with observational settings.} The causal arm evaluates \texttt{Qwen3.5} at 0.8B--9B, whereas Sections~\ref{sec:4.4} and~\ref{sec:6} use \texttt{Qwen3.8-27B}. A 27B causal arm was omitted because no \texttt{Qwen3.5-27B} checkpoint was available on the cluster, and substituting a different generation would confound scale with architecture; transmission magnitudes should not be extrapolated linearly to 27B.
\item \textbf{Silver-standard supervision.} All supervision labels lack human sign-offs (\texttt{expert\_\allowbreak{}signatures = 0}); this experiment quantifies criterion transmission rather than criterion validity.
\item \textbf{Non-thinking inference only.} Enabling thinking mode degraded latency by $15$--$57\times$ ($27$--$106$\,s vs.\ $1.87$\,s per item at 4B) and impaired format compliance: doubling \texttt{max\_\allowbreak{}tokens} from 4,096 to 8,192 left truncation virtually unchanged (47 vs.\ 48 items reaching \texttt{finish\_\allowbreak{}reason = length}; parseable rate $66.4\%$ vs.\ $65.6\%$), \texttt{thinking\_\allowbreak{}budget} limits were not honored (outputs of 138, 240, and 78 tokens for budgets of 512, 1,024, and unrestricted, with empty \texttt{reasoning\_\allowbreak{}content}), and parse failures were non-random with input length ($72.2\%$ for $<16\text{k}$, $76.9\%$ for $16\text{--}24\text{k}$, and $53.6\%$ for $>24\text{k}$). Notably, on this structured audit task, disabling thinking raised 4B parseability from $86/131$ ($65.6\%$) to $131/131$ ($100\%$).
\item \textbf{Held-out partition bias.} All 131 held-out items lie in the contested \texttt{red} zone, and $56/131$ ($42.7\%$) exceed the training length limit; this design maximizes sensitivity to criterion contrast, so absolute agreement rates do not represent corpus-wide averages.
\item \textbf{Training length truncation.} Filtering out $247/636$ ($38.8\%$) long training items biases the training distribution toward shorter document packages.
\item \textbf{Zero-shot baseline and epoch-1 schedule.} We did not include an un-fine-tuned zero-shot base-model arm under the neutralized prompt, and the 3-epoch run's epoch-1 checkpoint differs in cosine decay horizon from the 1-epoch main run.
\item \textbf{Two-seed noise estimate.} The seed control spans two seeds ($4.58\%$ two-seed disagreement) rather than a multi-seed variance distribution.
\item \textbf{Subset dilution.} Across all 131 held-out items, own-version versus cross-version gaps are diluted by the 69 items where \texttt{v1} and \texttt{v1.2.1} agree; directional transmission claims therefore focus on the 62 flipped items.
\item \textbf{Near-constant flipped labels.} Because each rubric version assigns $91.9\%$ of the 62 flipped items to its majority class, \texttt{v1.2.1} adapters achieve $\kappa \approx 0$ on flipped items; the primary transmitted quantity is the majority-class prior rather than item-level boundary discrimination.
\item \textbf{Verdict-only coverage.} The verdict-only control covers 0.8B, 4B, and 9B (2B was not run).
\end{enumerate}

\section{Synthesis: The Ruler Ladder}\label{sec:8}

\begin{figure}[!t]
\centering
\includegraphics[width=\linewidth]{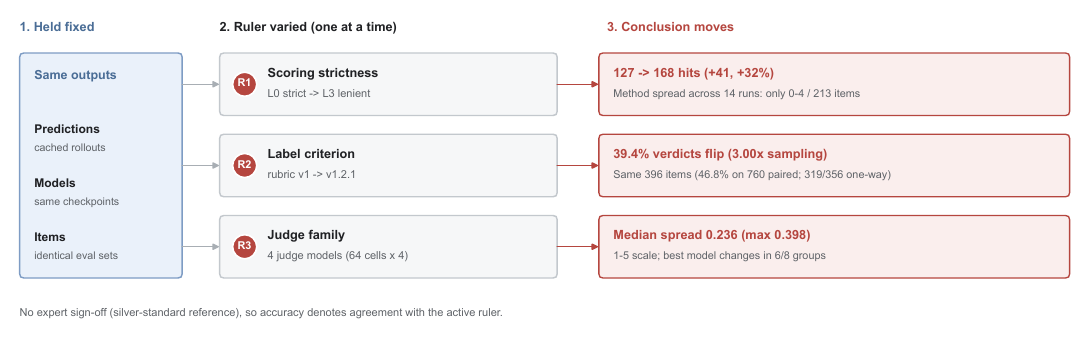}
\caption{\textbf{Shared causal structure across the three ruler axes (\texttt{R1}--\texttt{R3}).} Holding predictions, checkpoints, and evaluation items fixed while varying one measurement criterion shifts conclusions substantially across scoring strictness (\texttt{R1}), label/policy criteria (\texttt{R2}), and judge family (\texttt{R3}). Without expert sign-offs, reported scores represent agreement rates with the active silver-standard ruler.}
\label{fig:14}
\end{figure}

The three measurement axes examined in this study share a single structural pattern (Figure~\ref{fig:14}, Table~\ref{tab:25}): holding model outputs, checkpoints, and evaluation items fixed while varying a single criterion component shifts headline conclusions more strongly than changing the model or training method.

\begin{table}[!t]
\centering
\caption{Unified structure across the three measurement axes (\texttt{R1}--\texttt{R3}).}
\label{tab:25}
\small
\begin{tabularx}{\textwidth}{lXXX}
\toprule
Axis & Held Fixed & Varied Component & Observed Shift \\
\midrule
\textbf{R1:} Scoring strictness (artifact) & 213 items, 14 runs & \texttt{L0} strict $\to$ \texttt{L3} lenient & $127 \to 168$ hits ($+41$, $+32.3\%$) vs.\ 0--4 item method spread; checkpoints reorder \\
\textbf{R2:} Label/policy criterion (construct shift) & Same judge, items, and template & Rubric \texttt{v1} $\to$ \texttt{v1.2.1} & $46.8\%$ of 760 paired votes flip ($319/356$ one-way); $39.4\%$ on matched 396 items \\
\textbf{R3:} Judge family (artifact) & 64 cells, identical outputs & Choice among 4 LLM judges & Median spread $0.236$, max $0.398$ (1--5 scale); winning cell changes in $6/8$ groups \\
\bottomrule
\end{tabularx}
\end{table}

Section~\ref{sec:7.8} extends \texttt{R2} from evaluation time to training time: applying the same criterion shift to supervision records alters model weights ($74.81\%$ held-out disagreement at 4B vs.\ $4.58\%$ for seed variation), primarily by transmitting and amplifying the criterion's class prior. Four propositions summarize our empirical findings:

\paragraph{Proposition 1 (Stability is not correctness, and disagreement sources are strictly ordered).}
Without a human anchor, agreement metrics quantify stability relative to a reference. On a matched set of 396 items, disagreement follows $\text{criterion } (39.4\%) \gg \text{sampling } (13.1\%) > \text{model family } (12.1\%)$ (exact McNemar $b = 126, c = 22, p = 6.5 \times 10^{-19}$, $3.00\times$). Switching model families produces less disagreement than resampling the same model.

\paragraph{Proposition 2 (Criterion revisions reverse the direction of model alignment).}
On 380 paired contested items, rubric \texttt{v1} aligns $17.6\%$ of verdicts with original labels and $79.5\%$ with the two-model consensus, whereas rubric \texttt{v1.2.1} reverses this to $70.0\%$ with original labels and $21.8\%$ with the prior consensus. A criterion change can reverse which reference a majority of models appears to support.

\paragraph{Proposition 3 (Criteria propagate into weights with scale-dependent prior amplification).}
Two 4B LoRA adapters differing solely in the rubric behind their supervision disagree on $74.8\%$ of held-out items versus $4.6\%$ for a seed change (exact McNemar $p = 4.0 \times 10^{-28}$, $c = 0$). Models inherit and amplify the criterion's majority-class prior ($1.10\times$--$1.73\times$ relative to held-out label priors; $1.03\times$--$1.48\times$ relative to training priors), with amplification declining monotonically with scale. This imprint is reversible and dominated by the most recent supervision ($84.0\%$ disagreement with pure \texttt{v1} vs.\ $13.7\%$ with pure \texttt{v1.2.1}).

\paragraph{Proposition 4 (Criteria are decomposable, and policy-prompt effects dominate rubric text).}
Crossing rubric text with policy prompts shows that both levers independently move verdicts ($18.7\%$--$23.1\%$ rubric vs.\ $30.0\%$--$31.1\%$ policy) and trained-model predictions ($16.8\%$--$30.5\%$ vs.\ $48.1\%$--$61.1\%$). Policy-level adjudication instructions exert a larger influence than domain rubric text and undergo stronger amplification during fine-tuning.

\section{Operational Recommendations}\label{sec:9}

Based on these mechanisms, we recommend nine concrete practices for industrial post-training and agent evaluation:
\begin{enumerate}
\item \textbf{Freeze and version evaluation criteria alongside checkpoints.} Criterion revisions invalidate historical comparisons and alter what models learn during subsequent fine-tuning (Section~\ref{sec:7.8.6}). Re-run baselines whenever a criterion version changes.
\item \textbf{Report an explicit noise floor.} Pair single-model evaluations with at least a two-sample self-consistency rate ($14.7\%$ in our pipeline), and pair post-training comparisons with a same-label seed control ($4.58\%$ here) to anchor observed deltas against run-to-run variability.
\item \textbf{Prioritize programmatic verification over model consensus for checkable facts.} Properties decidable by deterministic code---verbatim quotation matching ($30.5\%$ non-verbatim in our stage-2 audit), character encoding integrity, and tool-log presence---should be verified programmatically rather than delegated to LLM judges.
\item \textbf{Adopt a three-layer reference hierarchy.} Separate evaluation into (i) programmatic facts, (ii) versioned silver standards (agent adjudication with targeted spot checks), and (iii) multi-family agreement, reporting agreement rates per layer rather than claiming unanchored accuracy.
\item \textbf{Report judge identity, missing-verdict rates, and complete-case scores.} Absolute ratings from a single LLM judge are non-comparable across runs, and judge strictness can co-vary with parsing failures (as with \texttt{qwen4-max} missing verdicts in $64/64$ cells).
\item \textbf{Track criterion--item conflicts as a first-class dataset attribute.} In our corpus, $38.3\%$ of items carry conflict flags between item-specific rules and the global rubric, and flagged items are enriched $2.58\times$ among jointly overturned items and $1.63\times$ among rubric-flipped items.
\item \textbf{Lock the evaluation harness when comparing models.} Varying templates, decoding settings, or error-handling logic across runs conflates infrastructure artifacts with model capability (e.g., the spurious $47$--$55$\,pp spread in our initial IFBench pass; Section~\ref{sec:4.5}).
\item \textbf{Specify the exact scoring definition even on public benchmarks.} IFBench ships four official scoring definitions whose within-model spread spans $5.60$--$9.57$\,pp on identical outputs; reporting only a single composite score obscures scoring-rule sensitivity.
\item \textbf{Version rubric text and policy prompts independently.} Because domain rules and adjudication policy prompts have distinct magnitudes and training amplification profiles (Section~\ref{sec:7.8.8}), bundling both under a single version tag conflates separate causal levers.
\end{enumerate}

\section{Limitations}\label{sec:10}

\begin{itemize}
\item \textbf{Single organization and confidential corpus.} Our internal data originate from one production system, and raw document packages and item texts cannot be released under enterprise confidentiality constraints. External validity is partially demonstrated on IFBench (Section~\ref{sec:4.5}), which covers verifiable instruction following rather than tool calling or multi-document auditing.
\item \textbf{Absence of human anchors.} Because \texttt{expert\_\allowbreak{}signatures = 0}, all internal metrics quantify agreement with silver standards or deterministic programmatic checks rather than human ground-truth accuracy.
\item \textbf{Within-run scope for Mechanism~3.} The two observational GRPO runs (Section~\ref{sec:6.1}) differ across eight hyperparameters, and an attempted two-seed replication was confounded by step-scaled warmup schedules, differing rollout instances, and unseeded sampling. Training-side RL run-to-run variance therefore remains unmeasured, and Mechanism~3 relies exclusively on within-run window dependence.
\item \textbf{Causal-arm constraints.} Section~\ref{sec:7.8} uses \texttt{Qwen3.5} (0.8B--9B) whereas Sections~\ref{sec:4.4} and~\ref{sec:6} use \texttt{Qwen3.8-27B}; additional constraints (non-thinking inference, contested \texttt{red}-zone held-out set, $38.8\%$ training length filtering, two-seed control, omission of 2B in verdict-only supervision, and absence of a zero-shot base-model arm) are detailed in Section~\ref{sec:7.8.10}.
\item \textbf{Non-random endpoint moderation missingness.} Content-moderation filters dropped $0.00\%$ to $4.50\%$ of items across evaluation runs, disproportionately affecting longer inputs (median $+7,094$ to $+8,674$ tokens) and control-group items (detailed in Appendix~\ref{app:moderation}).
\item \textbf{Small-sample silver comparison and integration failures.} The three-family-versus-silver-standard comparison in Section~\ref{sec:7.4} has small sample size ($n = 20$--$30$, enriched for contested items) and provides directional evidence only. In Section~\ref{sec:5}, failures of the two non-flash external models reflect serving integration errors rather than task performance.
\end{itemize}

\section{Conclusion}\label{sec:11}

Treating evaluation sensitivity as a measurable, decomposable quantity reveals a consistent hierarchy in our production post-training stack: \textbf{criterion $\gg$ sampling $>$ model family}. Holding model outputs fixed and relaxing scoring strictness moves 213-item tool-calling hits from 127 to 168 ($+41$, $+32.3\%$) against a 0--4 item method spread while reordering checkpoints; the same dominance appears on a 15-run document-audit ladder and across IFBench's four official scoring definitions. Holding judge outputs fixed and revising the adjudication rubric flips $46.8\%$ of 760 paired votes ($319/356$ in one direction), reverses alignment with original labels on contested items from $17.6\%$ to $70.0\%$, and produces $3.00\times$ more disagreement than sampling noise on a matched 396-item set ($39.4\%$ vs.\ $13.1\%$ sampling and $12.1\%$ model family; exact McNemar $p = 6.5 \times 10^{-19}$).

Furthermore, multi-family consensus measures stability rather than correctness: three-family consensus agrees with the silver standard on only $46$--$57\%$ of diagnostic items, comparable to original labels ($43$--$48\%$). Where deterministic verification is possible---such as exact quotation checks showing that $30.5\%$ of required verbatim quotes are non-verbatim---programmatic checks provide an anchor-free validation layer.

Finally, criteria do not remain confined to evaluation scripts; they propagate directly into model weights. Two 4B LoRA adapters differing only in the rubric version behind their supervision disagree on $74.8\%$ of held-out items versus $4.6\%$ for a seed change ($p = 4.0 \times 10^{-28}$, $c = 0$), transmitting and amplifying the majority-class prior most strongly in smaller models ($1.10\times$--$1.73\times$ relative to held-out priors; $1.03\times$--$1.48\times$ relative to training priors). This transmission is reversible, persists without rationale text, and decomposes into rubric-text and policy-prompt levers, with policy prompts dominating. Treating the evaluation criterion as a versioned, audited, first-class engineering artifact is therefore essential for reliable post-training decisions.

\begingroup
\small\sloppy
\bibliographystyle{plain}
\bibliography{references}
\endgroup

\appendix

\section{Audit Notes and De-Identified Protocol Details}\label{app:details}

\subsection{Alignment of \texorpdfstring{\texttt{clean\_format}}{clean\_format} and \texorpdfstring{\texttt{outcome}}{outcome} Fields (Setting A)}\label{app:clean}

In the 213-item tool-calling evaluator (Section~\ref{sec:4.1}), each output file records both \texttt{clean\_\allowbreak{}format} and \texttt{outcome}. The \texttt{clean\_\allowbreak{}format} boolean applies \texttt{L0}-equivalent format checks (rejecting any leading prose or formatting wrapper around the tool call, yielding 179 format-clean outputs on the base run), whereas \texttt{outcome} applies \texttt{L3} task-level leniency (allowing prose prefixes, string normalization, and omitted optional parameters, yielding 168 task hits). Because the two columns evaluate different rungs of the strictness ladder within the same result file, combining them without explicit rung labels conflates format compliance with functional accuracy.

\subsection{De-Identified Summary of the \texorpdfstring{\texttt{v1} $\to$ \texttt{v1.2.1}}{v1 to v1.2.1} Criterion Shift and Data Release Scope}\label{app:rubric}

Under enterprise confidentiality constraints, raw delivery-package documents, domain-specific rubric clauses, and the item-level list of 400 jointly overturned records (Section~\ref{sec:7.1}) remain internal. Structurally, the migration from \texttt{v1} to \texttt{v1.2.1} combined two separable modifications quantified in Section~\ref{sec:7.8.8}: (i) \textbf{rubric-text refinements} clarifying domain checklist boundaries across versions \texttt{v1} $\to$ \texttt{v1.1} $\to$ \texttt{v1.2} $\to$ \texttt{v1.2.1p}, which produced non-monotonic verdict shifts and decaying adjacent flip rates ($25.70\% \to 16.38\% \to 7.32\%$); and (ii) a \textbf{policy-prompt revision} changing the default adjudication directive for items lacking sufficient affirmative evidence, shifting borderline cases systematically from \emph{Insufficient evidence} to \emph{Not satisfied} ($319/356$ paired flips in Section~\ref{sec:7.2} and $53/62$ held-out flips in Section~\ref{sec:7.8.1}).

\subsection{Content-Moderation Missingness Across Evaluation Runs}\label{app:moderation}

Automated endpoint content-moderation filters introduced non-random missingness across four external-API evaluation runs in Setting~B while leaving the local baseline run unaffected ($0.00\%$ blocked): specifically, $3.38\%$ (with retries on the revised-rubric run), $4.00\%$ (single-pass third-family run), and $4.50\%$ / $4.00\%$ (two repeated-sampling temperature-$0.7$ passes). Because filtering depended on the serving endpoint rather than the evaluated model, blocked records were excluded from paired denominators. Across all four affected runs, blocked items were systematically longer than retained items (median \texttt{input\_\allowbreak{}tokens} higher by $7,094$--$8,674$ tokens) and occurred more frequently in the non-contested control subset than in the contested subset.

\end{document}